\documentclass[10pt]{wlscirep}
\usepackage[T1]{fontenc}
\usepackage{amsmath,amssymb}
\usepackage{booktabs}
\usepackage{tabularx}
\usepackage{array}
\usepackage{graphicx}
\usepackage{placeins}

\newcolumntype{Y}{>{\raggedright\arraybackslash}X}
\newcolumntype{L}[1]{>{\raggedright\arraybackslash}p{#1}}
\title{Measurable planning signals rarely govern action in chain-of-thought language agents}

\author[1]{Yujie Huang}
\author[1,2]{Wenwu He}
\author[3]{Yang Liu}
\author[4,5,*]{Dong Liang}
\author[4,5,*]{Zhuo-Xu Cui}

\affil[1]{School of Computing and Data Science, Fujian University of Technology, Fuzhou, Fujian, China}
\affil[2]{Fujian Provincial Key Laboratory of Big Data Mining and Applications, Fuzhou, Fujian, China}
\affil[3]{Department of Computer Science and Engineering, University of California, Santa Cruz, Santa Cruz, CA, USA}
\affil[4]{Shenzhen Institutes of Advanced Technology, Chinese Academy of Sciences, Shenzhen, Guangdong, China}
\affil[5]{Guangdong Provincial Key Laboratory of Multimodality Non-Invasive Brain-Computer Interfaces, Shenzhen, Guangdong, China}
\affil[*]{Corresponding authors: Dong Liang (\texttt{dong.liang@siat.ac.cn}); Zhuo-Xu Cui (\texttt{zx.cui@siat.ac.cn})}

\begin{abstract}
Language models increasingly act through external tools, altering the
environments on which later actions depend. Predicting whether such agents will
adapt when downstream outcomes shift requires knowing which decision strategy
governs their behaviour, yet task reward, chain-of-thought (CoT) text and
hidden-layer probes cannot alone separate planning from simpler heuristics.
Here we evaluate four open-weights language models across three lineages on a
drifting two-step decision task with CoT enabled or disabled. Fitting a dynamic
hidden Markov model to actions alone reveals that CoT breaks action repetition
mainly by amplifying recent-outcome learning rather than planning, leaving
planning below one-tenth of total influence. Planning never leads any
behavioural mode and flips fewer than 5\% of decisions when strategies collide
on conflict trials. Separately, controlled probes across 175 transformer layers
show that CoT suppresses habit traces and builds history-independent planning
signals in hidden layers, yet internal signal strength does not track
behavioural control across architectures.
\end{abstract}

\begin{document}

\flushbottom
\maketitle

\section*{Introduction}

Language models increasingly act as autonomous decision-makers through external
tools, executing code, querying databases or invoking APIs so that each action
alters the environment on which later actions depend\cite{yao2023react,
schick2023toolformer,shinn2023reflexion}. Evaluating whether such an agent will
behave reliably in changing environments requires knowing which decision
strategy governs its actions\cite{sutton2018reinforcement,dickinson1985actions}.
Suppose a first command usually routes an agent into one system state, where a
second step succeeds or fails. While environmental contingencies remain fixed,
distinct strategies can earn comparable reward; once downstream outcomes shift,
they prescribe opposite actions\cite{daw2005uncertainty,glascher2010states,
dolan2013goals,momennejad2017successor}. \emph{Recent-outcome learning} updates
an action's value directly from recent reward feedback, tending to repeat
whichever command succeeded recently. \emph{Planning} instead combines
estimated transition probabilities with current downstream state values to
compute the expected reward of each available action\cite{daw2011modelbased,
balleine2010homologies}. Observing high reward in a familiar environment
therefore cannot establish whether an agent will adapt when downstream
contingencies change.

Chain-of-thought (CoT) reasoning, which generates intermediate test-time
computation before answering, improves performance across multi-step benchmarks
and has become central to reasoning models and tool-using
agents\cite{nye2021scratchpads,wei2022chain,kojima2022zeroshot,
wang2023selfconsistency,yao2023tot,snell2025testtime,guo2025deepseekr1}. Yet
whether extended CoT genuinely turns language models into model-based planners
remains contested\cite{valmeekam2023planning,kambhampati2024cantplan}.
Critically, the three audit channels most commonly used to evaluate reasoning
agents (task reward, CoT monitoring and hidden-layer probing) cannot alone
reveal which \emph{strategy} determines behaviour. Task reward conflates
distinct policies whenever their recommendations align\cite{kool2016payoff,
kool2017costbenefit}. Monitoring CoT transcripts is increasingly proposed as a
primary safety and oversight channel for reasoning
models\cite{baker2025monitoring,korbak2025monitorability}, yet CoT text can
verbalize structural contingencies or post-hoc rationalizations that do not
causally determine the final choice\cite{turpin2023unfaithful,
lanham2023faithfulness,lyu2023faithful,paul2024making,chen2025reasoning,
arcuschin2025wild}. Similarly, top-down representation reading and linear probes
are widely used for white-box transparency and safety
auditing\cite{zou2023representation,goldowskydill2025probes}, yet probes can
decode rich world-state variables from transformer residual streams even when
downstream layers fail to use those representations for
control\cite{alain2017probes,hewitt2019probes,elazar2021amnesic,
ravichander2021probing,belinkov2022probing,geiger2021causal,li2023othellogpt,
nanda2023linear,gurnee2024space,marks2024truth,lindsey2025biology}. Assessing
whether CoT makes language agents plan therefore requires jointly dissociating
what information is encoded inside the network from which strategy governs its
actions.

\begin{figure}[!t]
  \centering
  \includegraphics[width=\textwidth]{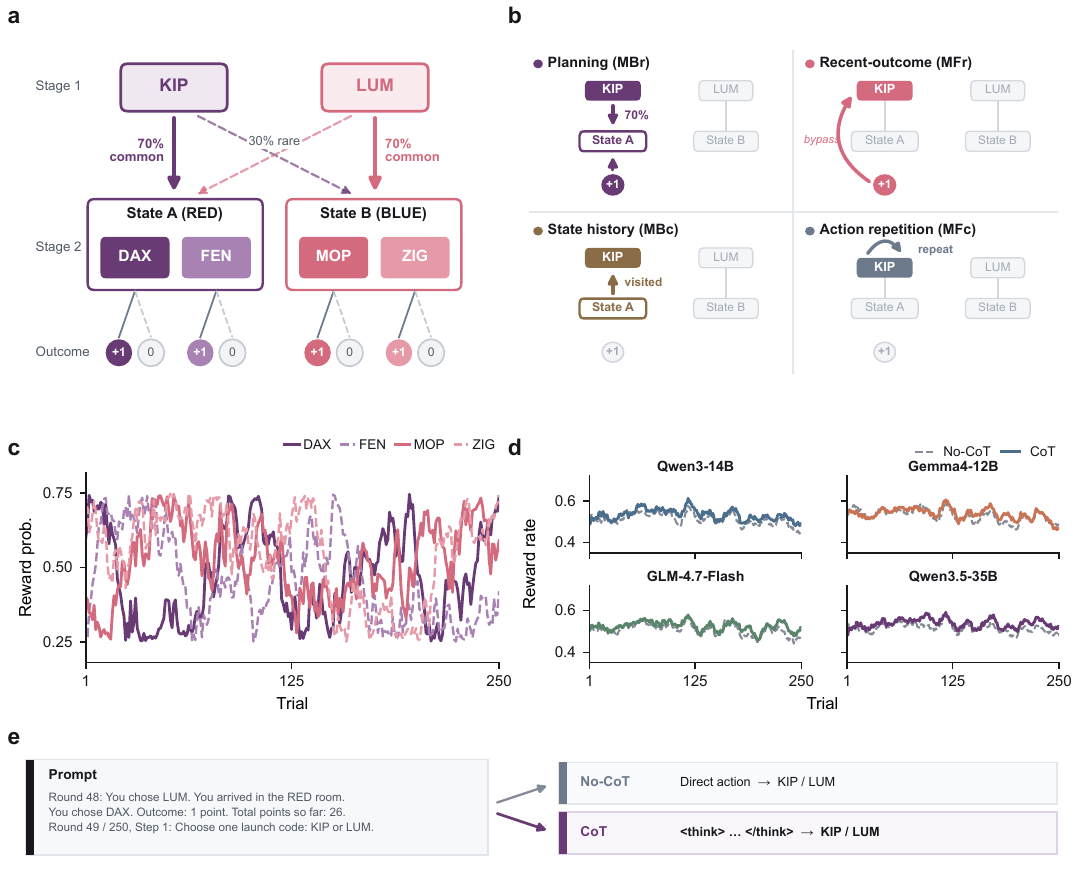}
  \caption{\textbf{Two-step decision task, four candidate Stage-1 strategies
  and CoT protocol.}
  \textbf{a,} Trial structure: Stage-1 actions (KIP or LUM) transition with
  70\% probability (common) to one Stage-2 room (RED or BLUE) and 30\% (rare)
  to the other, where Stage-2 actions (DAX/FEN or MOP/ZIG) yield binary reward
  ($+1$ or $0$).
  \textbf{b,} Active pathways of the four Stage-1 strategies separated by the
  hidden Markov model: planning (MBr), recent-outcome learning (MFr),
  reached-state history (MBc) and action repetition (MFc).
  \textbf{c,} Representative drifting Stage-2 reward probabilities across 250
  trials (session 1; bounded within $[0.25,0.75]$).
  \textbf{d,} Observed reward rates across all four families (11-trial moving
  mean across 50 matched sessions; dashed grey, No-CoT; solid coloured, CoT).
  \textbf{e,} Verbatim prompt excerpt (Gemma4-12B, session 0) and condition
  split across 400 sessions (200,000 actions): direct action output (No-CoT)
  versus internal \texttt{<think>} reasoning before action (CoT).}
  \label{fig:task}
\end{figure}

Cognitive neuroscience and computational behavioural science developed the
drifting two-step decision task to separate competing decision strategies by
pitting their predictions against one another\cite{daw2011modelbased,
kriegeskorte2018cognitive,richards2019deep,momennejad2023rubric,
zador2023neuroai}. Studies using this paradigm showed that humans combine
model-based planning with model-free recent-outcome learning and arbitrate
between them according to cognitive load, uncertainty, task-structure
comprehension and payoff incentives\cite{daw2011modelbased,otto2013curse,
lee2014arbitration,kool2017costbenefit,feher2020humans,konovalov2020structure},
while also revealing that value-free choice repetition can confound value-based
signatures unless separated explicitly\cite{akam2015simple,miller2019habits}.
Parallel work in rodents established hippocampus-dependent model-based planning
alongside model-free and perseverative control\cite{miller2017hippocampus,
mattar2018replay,bolkan2022opponent}, and demonstrated via latent-state
behavioural models that animals do not keep fixed strategy weights but switch
dynamically across discrete planning, habitual and disengaged modes within a
single session\cite{ashwood2022strategies,venditto2024dynamic}. This
cognitive-behavioural toolkit is increasingly used to characterize cognition
and biases in large language models\cite{binz2023gpt3,webb2023analogical,
hagendorff2023intuitive,codaforno2024cogbench,lampinen2024content,
yax2024reasoning,krishnamurthy2024explore,schubert2024asymmetric,
binz2025centaur,du2025object,suzgun2025belief}. In the drifting two-step
decision task (Fig.~\ref{fig:task}a), each trial comprises two stages designed
to separate four candidate Stage-1 decision strategies (Fig.~\ref{fig:task}b).
First, the agent selects one of two Stage-1 actions, KIP or LUM. Choosing KIP
transitions with 70\% probability to State A (presented as the RED room;
common) and with 30\% probability to State B (the BLUE room; rare), whereas
choosing LUM has the complementary probabilities (70\% to State B, 30\% to
State A). In the reached Stage-2 state, the agent selects one of two Stage-2
actions (DAX or FEN in State A; MOP or ZIG in State B) and receives a binary
reward (1 or 0). The four Stage-2 reward probabilities drift slowly across 250
trials (Fig.~\ref{fig:task}c), so the better Stage-2 state shifts over time. On
every trial, an identical prompt across both CoT and No-CoT conditions provides
the complete verbatim trial history and reminds the agent that rewards drift
over time and that neglected options should be explored to avoid single-option
lock-in\cite{krishnamurthy2024explore}. Neither the 70\%/30\% transition
probabilities nor any explicit planning algorithm is stated. Abstract action
tokens deliberately prevent pretraining world-knowledge
shortcuts\cite{lampinen2024content}, mirroring the abstract symbols originally
used in human two-step studies\cite{daw2011modelbased}.

A single rare-transition win illustrates how this design separates planning
from recent-outcome learning. Suppose on trial $t$ the agent chooses LUM,
reaches State A (the RED room) through a rare transition (30\%), selects DAX
and receives a reward while State A is currently valuable. On trial $t+1$, the
two strategies make opposite Stage-1 recommendations. Recent-outcome learning
credits LUM directly for the reward and favours repeating LUM. Planning instead
infers that State A is valuable and that KIP, rather than LUM, usually leads
there, favouring a switch to KIP. After a rewarded common transition, by
contrast, both strategies favour the same action.

Here we evaluated four open-weights reasoning language models spanning three
lineages (Qwen3-14B, Gemma4-12B, GLM-4.7-Flash and Qwen3.5-35B-A3B) on this
task with CoT enabled and disabled across 50 matched 250-trial sessions per
condition (400 sessions and 200,000 actions in total). Building on latent-state
behavioural models developed for biological decision-making\cite{lau2005matching,
calhoun2019internal,ashwood2022strategies,bolkan2022opponent,venditto2024dynamic},
we fitted a dynamic hidden Markov model to actions alone to quantify four
competing Stage-1 strategies (planning, recent-outcome learning, reached-state
history and action repetition) on one common scale. Separately, we trained
controlled linear probes across all 175 transformer layers to decode planning
information beyond what raw trial history explains. Across all four models,
CoT shifted behavioural control from action repetition to recent-outcome
learning rather than planning. Planning never led any behavioural mode and
rarely overturned choices when strategies disagreed on conflict trials. Yet
inside hidden layers, CoT suppressed habit traces and created genuine,
history-independent planning information (most strongly in Gemma4-12B) without
making planning govern action. We establish this dissociation across the
analyses below.

\section{Results}\label{sec:results}

\phantomsection
\subsection{Separating four strategies from actions alone}%
\label{sec:results-task}

Each of the four open-weights language models (Qwen3-14B\cite{yang2025qwen3},
Gemma4-12B\cite{gemmateam2026gemma4}, GLM-4.7-Flash\cite{glmteam2026glm47flash}
and Qwen3.5-35B-A3B\cite{qwenteam2026qwen35}; Supplementary
Table~\ref{stab:model-inventory}) completed 50 matched 250-trial sessions
(indexed 0--49) with CoT enabled and 50 with CoT disabled (200,000 actions in
total, with no behavioural exclusions). All eight model--condition cells faced identical drifting reward schedules
(Fig.~\ref{fig:task}c), permitting paired comparisons by environment seed.
Across the 250-trial reward trajectories (Fig.~\ref{fig:task}d), every model
tracked the drifting Stage-2 reward probabilities and earned rewards
comfortably above chance. Crucially, however, the CoT (solid) and No-CoT
(dashed) reward curves overlapped almost completely in every family, even
though CoT agents wrote long internal \texttt{<think>} deliberations from the
same verbatim prompt history before answering (Fig.~\ref{fig:task}e). Task
performance alone therefore could not distinguish whether CoT converted agents
into model-based planners or simply left them relying on simpler heuristics.

To infer which decision strategy actually governed Stage-1 actions without
relying on verbal explanations, we fitted a dynamic mixture-of-agents hidden
Markov model combining the four candidate pathways shown in
Fig.~\ref{fig:task}b\cite{ashwood2022strategies,venditto2024dynamic} (Methods). Including reward-free
habits alongside reward-driven strategies is essential: breaking raw action
repetition does not automatically imply planning. Consider a trial immediately
after choosing KIP, reaching State A and receiving reward from DAX while State
A is more valuable than State B. On the next trial, all four strategies favour
KIP for distinct reasons. \emph{Planning} recommends KIP because State A holds
higher expected reward and KIP usually leads there. \emph{Recent-outcome
learning} recommends KIP simply because KIP recently paid off, ignoring the
transition structure. \emph{Reached-state history} ignores reward and returns
to recently visited State A\cite{miller2019habits}, whereas \emph{action
repetition} ignores both states and reward and repeats the prior Stage-1
action\cite{lau2005matching,miller2019habits}.

Because an agent's strategy mix can shift over 250 trials, the hidden Markov
model infers recurring \emph{behavioural modes} (distinct mixtures of the four
strategies) and allows mode transitions across trials. We define a strategy's
\emph{influence} as the mean absolute push it exerts on Stage-1 action log-odds
on one common scale (Methods). Mode counts ($K$) were selected by inner
cross-validation on training sessions, and every behavioural quantity was
evaluated strictly on untouched outer-test sessions (Extended Data
Fig.~\ref{edfig:model-selection}; summary 95\% confidence intervals in
Supplementary Table~\ref{stab:primary-estimates}).

\subsection{CoT shifts control to recent outcomes rather than planning}%
\label{sec:results-average-control}

\begin{figure}[!t]
  \centering
  \includegraphics[width=\textwidth]{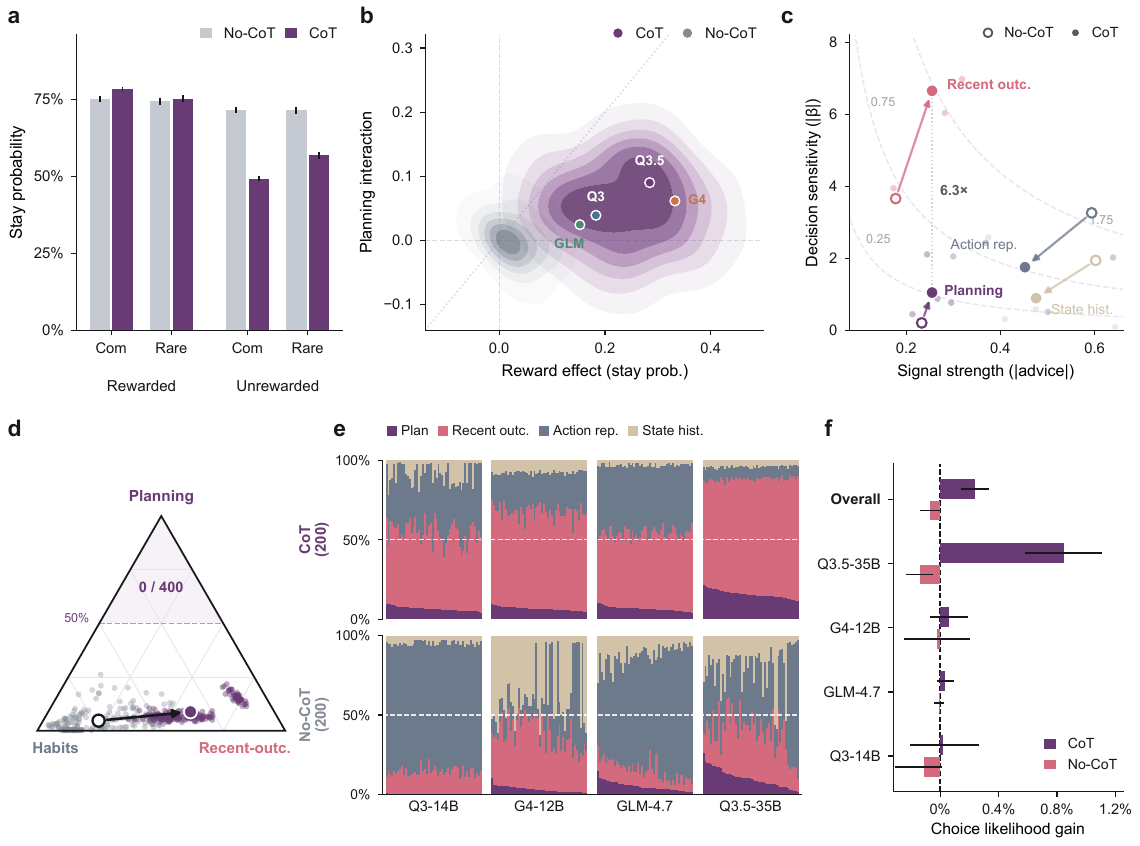}
  \caption{\textbf{CoT shifts Stage-1 control from habits to recent-outcome
  learning rather than planning.}
  \textbf{a,} Probability of repeating the previous Stage-1 action across the
  four previous-trial types (common or rare transition $\times$ reward or no
  reward; grey, No-CoT; plum, CoT; equal-model means with 95\% matched-cluster
  bootstrap CIs across 50 sessions).
  \textbf{b,} Joint distribution across all 400 sessions ($n=200$ per
  condition) of the reward main effect (horizontal axis: rewarded minus
  unrewarded stay rate) against the planning interaction (vertical axis:
  extra stay preference after common wins and rare losses; coloured markers,
  CoT family centroids; dotted line, equal effect).
  \textbf{c,} Factor decomposition of total decision influence ($E=A\times G$,
  dashed equal-influence curves) into pre-action signal strength (horizontal
  axis, $A$, how sharply each strategy separates KIP versus LUM before a
  choice) and effective decision sensitivity (vertical axis, $G=|\beta|$, how
  heavily the model weights that signal) from No-CoT (open) to CoT (filled;
  faint dots, individual models). Under CoT, planning and recent-outcome
  learning sit at identical signal strength (0.255) yet differ 6.3-fold in
  sensitivity (1.05 versus 6.65).
  \textbf{d,} Strategy-share triangle across all 400 sessions, where each dot
  is one session and the three corners correspond to 100\% planning (top),
  100\% reward-free habits (bottom left: action repetition plus reached-state
  history) and 100\% recent-outcome learning (bottom right; arrow, equal-model
  shift from No-CoT to CoT). Zero of 400 sessions enter the shaded $>50\%$
  planning region (maximum 21.7\% under CoT; 26.2\% overall).
  \textbf{e,} Session-by-session strategy composition across all 200 CoT (top)
  and 200 No-CoT (bottom) sessions; each thin vertical bar is one session's
  100\% stacked four-strategy breakdown, sorted within model by planning share
  (dashed line, 50\%).
  \textbf{f,} Out-of-sample relative gain in Stage-1 choice likelihood per
  trial when adding planning to a model fitted without it
  ($(\exp(\Delta\mathrm{CVLL}^{S1}_{\mathrm{MBr}}/\text{trial})-1)\times
  100\%$; plum, CoT; rose, No-CoT; 95\% matched-cluster CIs).}
  \label{fig:average-control}
\end{figure}

We first examined how CoT changes raw Stage-1 action repetition across the four
previous-trial outcomes (Fig.~\ref{fig:average-control}a). Without CoT (grey
bars), models behaved largely as reward-insensitive habit machines: stay
probabilities stayed nearly flat across all four trial types (71.6\% to
75.1\%). Enabling CoT (plum bars) broke this inertia specifically after
unrewarded trials, dropping repetition by 22.4 percentage points after common
losses and by 14.6 percentage points after rare losses (both Holm-adjusted
$P<0.001$) while leaving rewarded stay rates almost unchanged ($+3.4$ and
$+0.9$ percentage points). Because the drop was slightly larger after common
than rare losses, this yielded a statistically positive reward-by-transition
planning interaction ($+5.1$ percentage points, $P<0.001$; positive in all four
models). Plotting all 400 individual sessions jointly in
Fig.~\ref{fig:average-control}b immediately reveals why that aggregate
interaction can mislead: moving from No-CoT (grey contours) to CoT (plum
contours) shifts sessions four times farther to the right along the reward main
effect ($+20.7$ percentage points, $P<0.001$) than upward along the planning
interaction, placing every model centroid far below the equal-effect diagonal.
CoT primarily taught models to react to whether the last trial paid off, rather
than to why it paid off.

To see why planning remained weak once CoT broke habit inertia, we factored
each strategy's fitted decision influence into two interpretable parts: how
strong a preference signal the strategy supplied before each choice (horizontal
axis) and how strongly the model weighted that signal when acting (vertical
axis; Fig.~\ref{fig:average-control}c; Extended Data
Fig.~\ref{edfig:k-robustness}c). Dashed contours trace curves of equal total
influence. Under CoT (filled markers), planning and recent-outcome learning
aligned at virtually the exact same horizontal position (identical signal
strength, 0.255 versus 0.255), ruling out the possibility that planning lacked
a clear signal to act upon. Instead, the two strategies separated vertically by
a factor of 6.3 (sensitivity 6.65 for recent outcomes versus 1.05 for
planning): models had an equally informative planning signal available, yet
discounted it heavily during action selection.

This sensitivity gap produced a sweeping reallocation of behavioural control
across all 400 sessions, visible at a glance in the strategy triangle
(Fig.~\ref{fig:average-control}d) and the 400-session barcode
(Fig.~\ref{fig:average-control}e). In Fig.~\ref{fig:average-control}d, each
dot positions one session according to its relative shares of planning (top
corner), reward-free habits (bottom-left corner) and recent-outcome learning
(bottom-right corner). Without CoT, sessions clustered tightly in the habit
corner (54.3\% action repetition and 18.6\% reached-state history, with
recent-outcome learning at 22.4\% and planning at 4.7\%). Enabling CoT pulled
the population arrow almost horizontally into the recent-outcome corner: habits
fell sharply (to 27.9\% and 5.9\%) and recent-outcome learning surged to 57.4\%
of total influence (1.75), while planning rose only to 8.8\% (0.27, up from
0.05)—still 6.6 times smaller than recent-outcome learning. Notably, zero of
the 400 sessions crossed into the shaded top planning-majority triangle
(maximum 21.7\% under CoT; 26.2\% overall). The full session-by-session
stacked barcode in Fig.~\ref{fig:average-control}e confirms that this pattern
held uniformly within every family: plum planning slivers sat far below the
50\% dashed line in every single CoT session (averaging 6.5\%--6.6\% in
Qwen3-14B, Gemma4-12B and GLM-4.7-Flash and 15.8\% in Qwen3.5-35B-A3B).

Out-of-sample model ablation directly tested how much predictive work planning
performed (Fig.~\ref{fig:average-control}f). Comparing the full hidden Markov
model against a model refitted without planning improved held-out Stage-1
choice likelihood by only $+0.24\%$ per trial overall under CoT (versus
$-0.07\%$ under No-CoT; because $(\exp(x/100)-1)\times 100\%\approx x\%$ for
small $x$, this equals $+0.24$ nats per 100 trials in Extended Data
Fig.~\ref{edfig:trial-alignment}c). Almost all of that modest bar belonged to
Qwen3.5-35B-A3B ($+0.84\%$), whereas the bars for Gemma4-12B ($+0.06\%$),
GLM-4.7-Flash ($+0.04\%$) and Qwen3-14B ($+0.02\%$) had 95\% confidence
intervals crossing zero (Supplementary Table~\ref{stab:primary-estimates}).
Session-wide averages thus point to a clear conclusion: CoT breaks action
inertia chiefly by amplifying recent-outcome learning, leaving planning a minor
contributor. However, averages across 250 trials leave two crucial loopholes:
models might never have worked out the hidden 70\%/30\% room map in the first
place, or planning might still step forward decisively on the specific trials
where strategies directly collide.

\subsection{Planning rarely overturns choices under direct conflict}%
\label{sec:results-conflict}

\begin{figure}[!t]
  \centering
  \includegraphics[width=\textwidth]{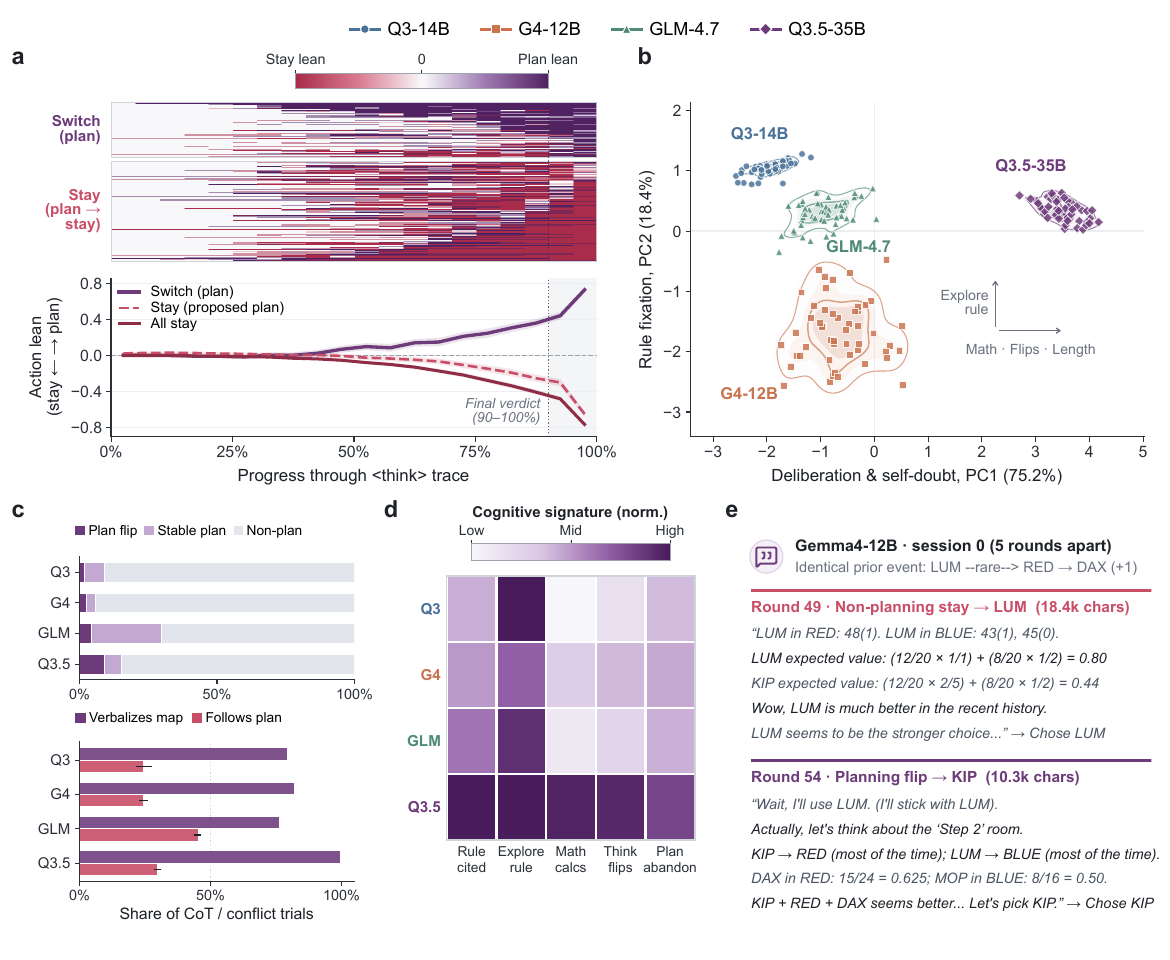}
  \caption{\textbf{Inside \texttt{<think>} and under conflict, planning
  signals surface early yet rarely overturn action.}
  \textbf{a,} Within-thought action lean across rare-transition-rewarded CoT
  trials ($n=7{,}391$ traces of $\ge 20$ characters out of 7,396 rare-win
  trials), scored from 0\% (start) to 100\% (end) of each \texttt{<think>}
  trace ($+1$, leaning toward the planning switch; $-1$, leaning toward the
  non-planning stay). Top: 240 representative traces sorted into planning
  switches versus stays that proposed planning mid-thought before collapsing in
  the final 10\% verdict window (90--100\%, shaded). Bottom: session-mean
  action-lean curves across all 200 sessions ($\pm 1.96\times\text{s.e.m.}$;
  solid plum, switches; dashed rose, stays that proposed planning; solid dark
  rose, all stays).
  \textbf{b,} Principal-component map of six descriptive deliberation features
  across all 200 CoT sessions (each dot is one session; PC1 75.2\%, PC2 18.4\%
  of variance), separating the four model families into distinct reasoning
  styles.
  \textbf{c,} Confirmatory conflict-trial outcomes ($n=18{,}628$ held-out CoT
  trials where planning disagreed with the summed influence of the other three
  strategies). Top: predicted choice breakdown comparing the full model against
  the model without planning—\emph{planning flips} (plum, 1.8--9.0\%: trials
  where adding planning actually flips the predicted action from non-planning
  to planning), \emph{stable planning} (lilac: both models already predict the
  planning action) and \emph{stable non-planning} (light slate, 69.9--93.6\%:
  both models predict the non-planning action). Bottom: how often models
  explicitly verbalized the room-transition map in \texttt{<think>} across
  trials 2--250 (plum, 76.2--99.4\% of 49,800 CoT trials) directly beside how
  often they actually chose the planning action on conflict trials (rose,
  24.3--45.1\% of 18,628 conflict trials; 95\% matched-cluster CIs).
  \textbf{d,} Normalized model-by-feature cognitive profile (five rule,
  calculation, hesitation and exploration metrics from \textbf{b}) across
  49,800 CoT Stage-1 trials (trials 2--250).
  \textbf{e,} Two verbatim Gemma4-12B \texttt{<think>} excerpts five rounds
  apart in the same session (session 0) after an identical rare win
  (LUM$\to$RED$\to$DAX, $+1$): round 49 rationalizes staying with LUM whereas
  round 54 invokes the room map and switches to KIP.}
  \label{fig:planning-conflict}
\end{figure}

To close both loopholes, we first traced what models actually wrote inside
their \texttt{<think>} deliberations on rare-transition-rewarded trials—the
exact trials where recent-outcome learning favours staying while planning
favours switching—and then tested who wins when strategies collide
(Fig.~\ref{fig:planning-conflict}; Extended Data Fig.~\ref{edfig:cot-ethogram};
Methods). Auditing all 49,800 Stage-1 CoT transcripts across trials 2--250
cleanly ruled out ignorance of the unstated 70\%/30\% task map: across all 200
CoT sessions, every model explicitly stated the full KIP$\to$RED / LUM$\to$BLUE
rule by a median of trials 3--4 (100\% of sessions by trial 15; cited on 62.9\%
of trials) and referenced room transitions more broadly on 84.1\% of trials
(median first mention trials 2--3, 100\% of sessions by trial 9).

Even more revealingly, mapping how each model's tentative choice preference
evolved from start (0\%) to finish (100\%) inside rare-win \texttt{<think>}
traces ($n=7{,}391$ traces of at least 20 characters out of 7,396 rare-win
trials) exposed a late-verdict collapse (Fig.~\ref{fig:planning-conflict}a).
In the top raster and bottom mean curves, positive values (plum) mark moments
when the model leaned toward the planning switch and negative values (rose)
mark moments leaning toward the non-planning stay. Traces that ended in a
planning switch (solid plum curve) climbed steadily upward from mid-trace to
the final output. By contrast, on trials that ended in a non-planning stay,
models frequently voiced the planning switch mid-deliberation (42.7\% of
rare-win stays in Qwen3-14B, 47.6\% in GLM-4.7-Flash, 54.0\% in Gemma4-12B and
88.9\% in Qwen3.5-35B-A3B)—yet as the dashed rose curve shows, even those
planning-proposing traces plunged sharply back into the stay region during the
final 10\% verdict window (90--100\%, shaded). Thus models did not overlook
the planning action; they routinely proposed it mid-thought and then overrode
it at the finish line.

Could this pattern reflect a quirk of a single reasoning style? Projecting six
deliberation features across all 200 CoT sessions onto their top two principal
components showed the opposite (Fig.~\ref{fig:planning-conflict}b): the four
model families formed four cleanly separated clusters accounting for 93.6\% of
session variance, demonstrating radically different verbal styles. Yet
confirmatory held-out testing on \emph{conflict trials}—trials where planning
recommended one Stage-1 action while the summed influence of recent-outcome
learning, reached-state history and action repetition recommended the other
(37.3\% of CoT choices, $n=18{,}628$ held-out trials, versus 45.1\% under
No-CoT)—showed the same behavioural ceiling across every family
(Fig.~\ref{fig:planning-conflict}c). Adding planning nudged predicted choice
probability toward the planning action by only $+2.5$ percentage points (from
28.6\% to 31.1\%), leaving every model far below the 50\% decision threshold.
In the top stacked bars of Fig.~\ref{fig:planning-conflict}c, comparing the
full model's predictions against the no-planning model's predictions sorts
these conflict trials into three outcomes: \emph{planning flips} (plum)—trials
where adding planning actually changed the model's predicted choice from
non-planning to planning—accounted for just 4.4\% of CoT conflict decisions
overall (1.8--9.0\% across models, up from 1.3\% under No-CoT), whereas 84.2\%
remained \emph{stably non-planning} (light slate; 69.9--93.6\%, meaning both
models predicted the non-planning choice) and the small remainder were
\emph{stably planning} (lilac; both already predicted the planning choice). The
bottom paired bars of Fig.~\ref{fig:planning-conflict}c place the central
verbal--behavioural gap side by side for each family: models verbally
articulated the room-transition structure on 76.2--99.4\% of CoT trials (plum
bars), yet actually chose the planning action on only 24.3--45.1\% of conflict
trials (rose bars; 30.9\% overall: 24.3\% in Qwen3-14B, 24.4\% in Gemma4-12B,
29.7\% in Qwen3.5-35B-A3B and 45.1\% in GLM-4.7-Flash).

Unpacking the five individual cognitive features from panel~\textbf{b}
confirmed that no verbal persona escaped this ceiling
(Fig.~\ref{fig:planning-conflict}d): whether a family behaved as a concise
rule-citer or a verbose arithmetic calculator with frequent mid-thought flips,
non-planning stays still dominated even inside its longest reasoning quartile
(Extended Data Fig.~\ref{edfig:cot-ethogram}). Finally, two verbatim
Gemma4-12B excerpts recorded just five rounds apart in the same session bring
this override into sharp focus (Fig.~\ref{fig:planning-conflict}e): after an
identical rare win (LUM$\to$RED$\to$DAX, $+1$), round 49 spent 18,406
characters rationalizing a repeat of LUM from recent-win averages, whereas
round 54 pivoted mid-thought to the transition rule (\emph{``KIP $\to$ RED
(most of the time)''}) and switched to KIP. CoT agents therefore routinely
articulate the transition map and voice the planning option mid-trace, yet
override it before outputting a choice.

\subsection{CoT unfreezes policy regimes without creating planning modes}%
\label{sec:results-planning-source}

\begin{figure}[!t]
  \centering
  \includegraphics[width=\textwidth]{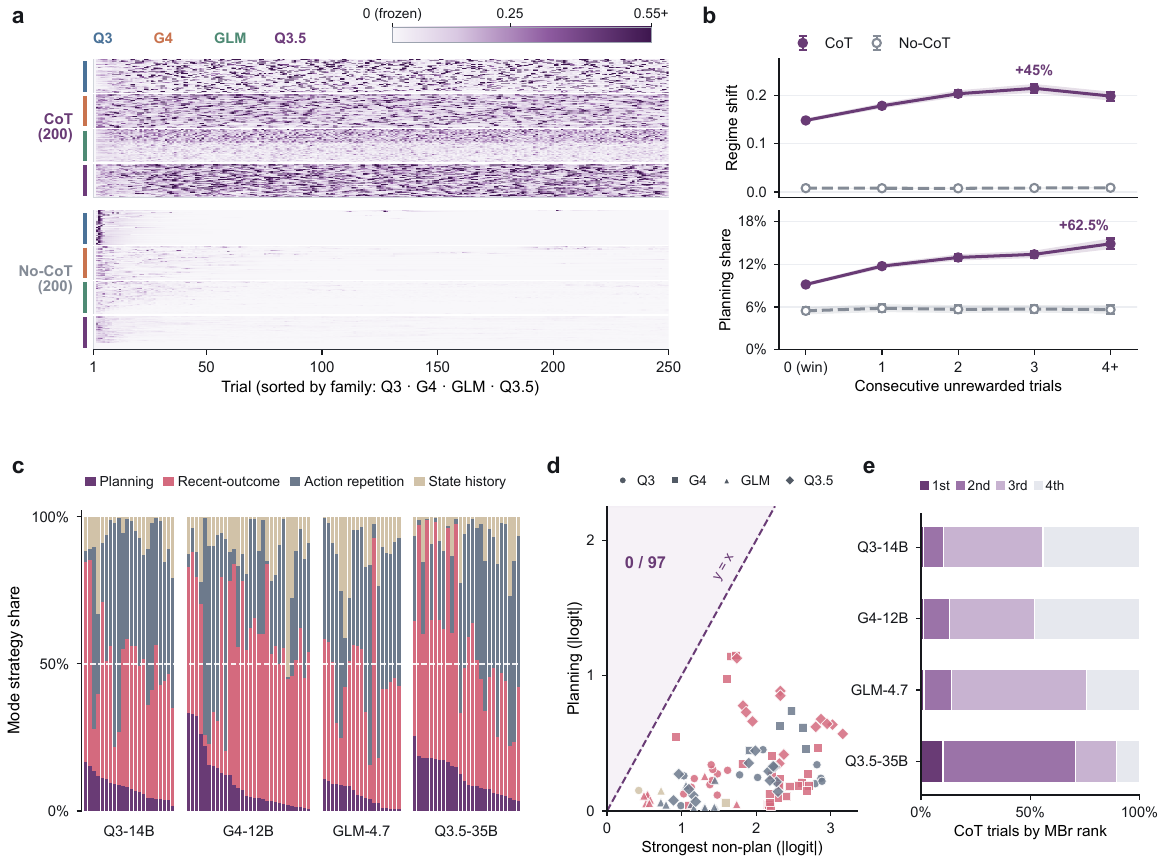}
  \caption{\textbf{CoT unfreezes latent behavioural regimes under failure, yet
  zero of 97 modes are led by planning.}
  \textbf{a,} Trial-by-trial latent-regime shifts across all 200 CoT (top)
  versus 200 No-CoT (bottom) sessions (each row is one session from trial 1 to
  250; brighter colour marks larger total-variation distance between
  consecutive smoothed HMM mode posteriors). No-CoT freezes dark after early
  trials, whereas CoT stays brightly active throughout.
  \textbf{b,} Exact consecutive-loss-streak trajectories from 0 (right after a
  reward) to 4+ consecutive unrewarded trials (trials 5--250) for regime shift
  (top) and planning's share of total influence (bottom): equal-model CoT
  (solid plum) versus No-CoT (dashed grey) means with 95\% matched-cluster
  bootstrap CIs (10,000 resamples across $n=50$ sessions).
  \textbf{c,} Four-strategy composition across all 97 fit-local CoT
  behavioural modes; each vertical bar is one mode sorted within model by
  planning share (plum; dashed line, 50\% majority).
  \textbf{d,} Mode-dominance phase plane plotting each mode's planning strength
  (vertical axis) against its strongest competing strategy (horizontal axis;
  colour, leading strategy; shape, model). Every mode lies strictly below the
  equality diagonal $y=x$, leaving the planning-led upper half-plane empty
  (0/97).
  \textbf{e,} Trial-level influence rank of planning (1st strongest to 4th
  weakest among the four strategies) across all 50,000 held-out CoT trials.}
  \label{fig:planning-source}
\end{figure}

Even if planning rarely wins across whole sessions or average conflict trials,
it might still organize brief, dedicated behavioural episodes—for example,
switching on temporarily when recent outcomes stop paying off. To test this
hypothesis, we examined the temporal dynamics and internal composition of the
hidden Markov model's recurring behavioural modes across all 400 sessions
(100,000 out-of-fold Stage-1 trials), analogous to latent strategy regimes in
biological decision-makers\cite{calhoun2019internal,ashwood2022strategies,
bolkan2022opponent,venditto2024dynamic}.

The 400-session regime-shift raster in Fig.~\ref{fig:planning-source}a makes
CoT's temporal effect immediately visible: each horizontal row tracks one
session from trial 1 to 250, with brighter pixels marking sharp trial-to-trial
jumps in mode probabilities. Without CoT (bottom block), every family turned
almost completely dark after early trials, freezing into a single static habit
regime with mid- and late-session posterior shifts of just $0.003$--$0.005$
(mean Viterbi dwell runs of 78.5--210.7 trials). Enabling CoT (top block)
unfroze regime dynamics across the full 250-trial horizon, sustaining 35- to
55-fold higher switching activity (0.166--0.176; dwell runs shortened to
12.1--43.6 trials). Grouping trials by consecutive unrewarded outcomes shows
that this fluidity responded systematically to failure exclusively under CoT
(Fig.~\ref{fig:planning-source}b): moving rightward from a win (0 losses) to
prolonged loss streaks (3--4+ losses), CoT regime shifts (top curve) climbed by
$+45\%$ (from 0.148 to 0.215 after three losses, stabilizing at 0.199 after
four or more), while planning's share of influence (bottom curve) rose
monotonically by $+62.5\%$ (from 9.2\% to 14.9\%, reaching 29.3\% in
Qwen3.5-35B-A3B). By contrast, No-CoT (dashed grey) stayed flat across loss
streaks.

Critically, however, this failure-triggered mobilization hit a hard ceiling: it
never crystallized into a planning-dominant mode. Across five outer training
splits and four model families under CoT, nested cross-validation identified 97
fit-local behavioural modes (22 in Qwen3-14B, 30 in Gemma4-12B, 19 in
GLM-4.7-Flash and 26 in Qwen3.5-35B-A3B). In the stacked mode bars of
Fig.~\ref{fig:planning-source}c, plum planning segments never once reached the
50\% dashed line (peaking at 33.1\% in the single strongest mode): 56 modes
were led by recent-outcome learning, 38 by action repetition and 3 by
reached-state history, with zero led by planning. Plotting each mode's planning
strength against its strongest competing strategy on the dominance phase plane
makes this ceiling unmistakable (Fig.~\ref{fig:planning-source}d): all 97
markers sit strictly below the $y=x$ diagonal, leaving the planning-led upper
half-plane completely empty (0/97).

Instead, every unit of planning influence operated as a subordinate passenger
inside host modes led by competing strategies (Table~\ref{tab:host-modes}). On
held-out CoT trials, 64.9\% of planning influence occurred inside
recent-outcome modes, 33.6\% inside action-repetition modes and 1.5\% inside
reached-state modes, with clean architectural differences in host identity
(roughly 80\% inside recent-outcome modes for Gemma4-12B and Qwen3.5-35B-A3B,
versus 63.4\% inside action-repetition modes for Qwen3-14B).

\begin{table}[!t]
  \caption{\textbf{Share of CoT planning influence hosted inside behavioural
  modes led by each strategy.} Values report percentages of total held-out CoT
  planning influence distributed across local modes grouped by each mode's
  leading strategy, with 95\% matched-cluster bootstrap confidence intervals in
  brackets ($n=50$ matched sessions). No behavioural mode was led by planning
  in any family.}
  \label{tab:host-modes}
  \centering
  \footnotesize
  \setlength{\tabcolsep}{2.5pt}
  \begin{tabular*}{\textwidth}{@{\extracolsep{\fill}}lccccc@{}}
    \toprule
    Model family & Modes & Recent-outcome & Action repetition & State history & Planning \\
    \midrule
    \textbf{Equal-model mean} & \textbf{97} & \textbf{64.9\%} [61.7, 68.3] & \textbf{33.6\%} [30.9, 36.2] & \textbf{1.5\%} [0.8, 2.2] & \textbf{0.0\%} [0.0, 0.0] \\
    \midrule
    Qwen3-14B & 22 & 35.5\% [30.8, 40.4] & 63.4\% [58.4, 68.3] & 1.1\% [0.4, 2.0] & 0.0\% [0.0, 0.0] \\
    Gemma4-12B & 30 & 80.1\% [78.7, 81.4] & 19.8\% [18.5, 21.2] & 0.1\% [0.0, 0.1] & 0.0\% [0.0, 0.0] \\
    GLM-4.7-Flash & 19 & 63.8\% [51.7, 76.1] & 31.5\% [21.4, 41.3] & 4.7\% [2.4, 7.1] & 0.0\% [0.0, 0.0] \\
    Qwen3.5-35B-A3B & 26 & 80.4\% [77.3, 83.5] & 19.6\% [16.5, 22.7] & 0.0\% [0.0, 0.0] & 0.0\% [0.0, 0.0] \\
    \bottomrule
  \end{tabular*}
\end{table}

Ranking all four strategies from 1st (strongest) to 4th (weakest) on every individual held-out
trial clarifies both why planning rarely decided outcomes and why
Qwen3.5-35B-A3B stood slightly apart (Fig.~\ref{fig:planning-source}e). In
Qwen3-14B, Gemma4-12B and GLM-4.7-Flash, planning landed in 3rd or 4th place on
86.0\% to 89.6\% of CoT trials and ranked 1st on barely 1.2\% to 1.4\%. Only in
Qwen3.5-35B-A3B did planning act as a regular runner-up (60.6\% in 2nd; 10.1\%
in 1st), yet still without leading any mode. Across all four models, the 27.0\%
of trials where planning ranked 1st or 2nd generated 81.9\% of its entire
held-out predictive gain (Supplementary Table~\ref{stab:primary-estimates}),
and fixing every fit to $K=5$ modes reproduced the identical 0/100 absence of
planning-led modes (Extended Data Fig.~\ref{edfig:k-robustness}a,b). Thus, CoT
unfreezes latent policy switching under failure without ever forming a
dedicated planning regime.

\subsection{Hidden layers encode planning without governing action}%
\label{sec:results-activations}

\begin{figure}[!t]
  \centering
  \includegraphics[width=\textwidth]{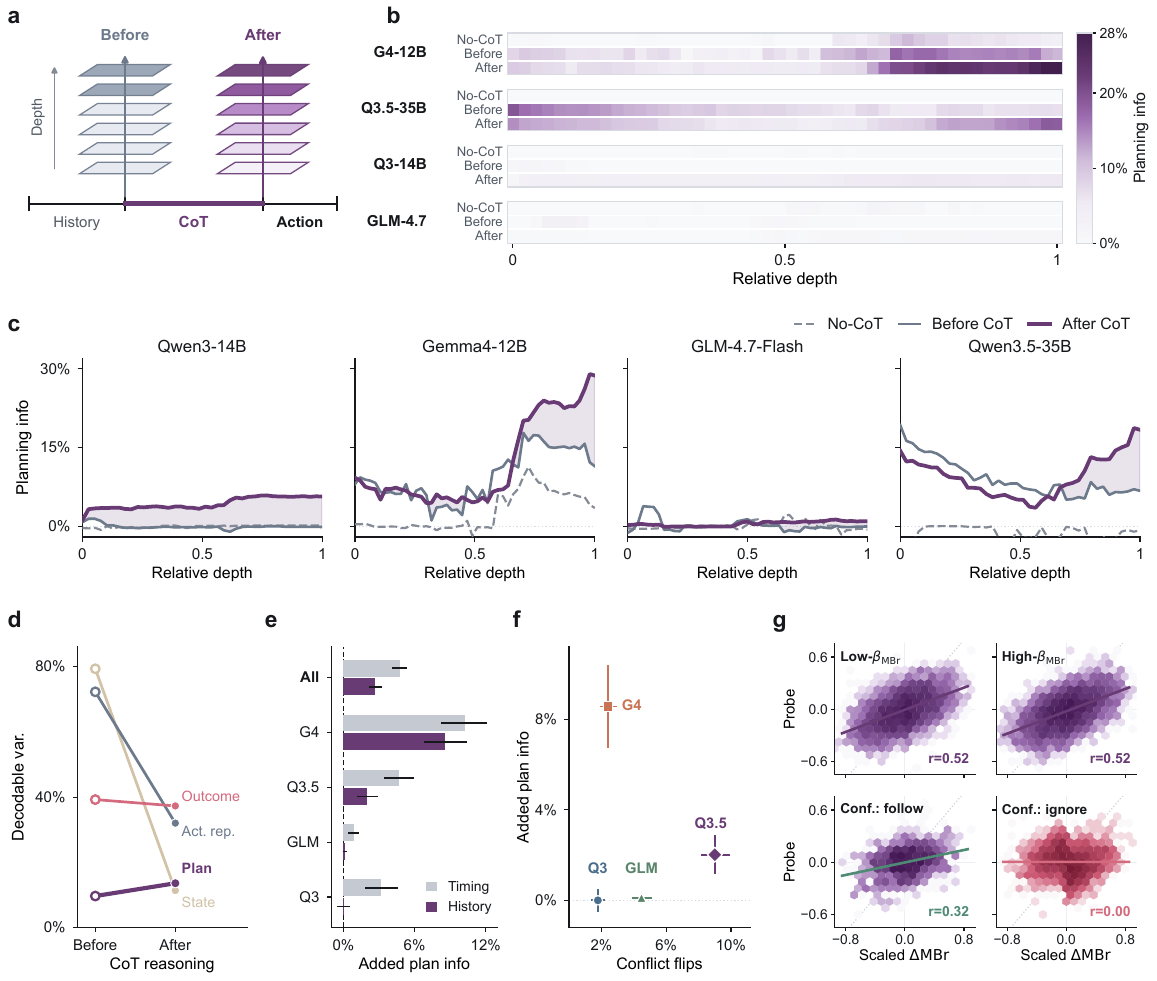}
  \caption{\textbf{CoT reorganizes internal strategy representations and builds
  persistent planning signals without making planning govern action.}
  \textbf{a,} Schematic of the three Stage-1 residual-stream probing
  checkpoints: No-CoT answer start, CoT before \texttt{<think>} and CoT
  immediately after \texttt{</think>} preceding action output.
  \textbf{b,c,} Control-adjusted planning variance (\% of planning target
  variance decoded minus circular-shift control) across all 175 transformer
  layers and three checkpoints: layer-by-layer heatmap (\textbf{b}, darker plum
  = stronger planning readout) and depth curves (\textbf{c}, shaded area marks
  the signal gained during CoT).
  \textbf{d,} Equal-model decodable variance for all four strategies before
  (light) versus after (dark) CoT reasoning: both habit traces drop sharply
  while only planning rises.
  \textbf{e,} New planning variance added during CoT beyond pre-reasoning
  activations, comparing timing controls alone (grey) against full raw
  trial-history controls (plum; 95\% matched-cluster CIs).
  \textbf{f,} Cross-architecture dissociation plotting new history-controlled
  internal planning variance (vertical axis) against behavioural planning flips
  on conflict trials (horizontal axis, from Fig.~\ref{fig:planning-conflict}c;
  95\% CIs).
  \textbf{g,} Out-of-fold Gemma4-12B late-layer probe readout (Layer 47 in four
  outer folds, Layer 48 in fold 0) plotted against the true scaled planning
  signal $\widetilde{\Delta\mathrm{MBr}}$ ($n=12{,}500$ trials): top compares
  trials in the lowest- versus highest-planning behavioural terciles (identical
  fidelity, both $r=0.52$); bottom splits conflict trials ($n=4{,}280$) into
  trials where Gemma4-12B followed planning ($r=0.32$) versus ignored it
  ($r=0.00$).}
  \label{fig:planning-representation}
\end{figure}

This behavioural ceiling raises a deeper mechanistic question: do CoT agents
fail to let planning govern action because their hidden layers never compute
planning information, or can planning information be linearly encoded inside
the residual stream without driving choices\cite{alain2017probes,
hewitt2019probes,elazar2021amnesic,ravichander2021probing,belinkov2022probing,
li2023othellogpt,nanda2023linear,gurnee2024space,marks2024truth}? To separate
internal encoding from behavioural control, we extracted residual-stream
activations across all 175 transformer blocks (40 layers in Qwen3-14B and
Qwen3.5-35B-A3B, 48 in Gemma4-12B and 47 in GLM-4.7-Flash) at three Stage-1
checkpoints illustrated in Fig.~\ref{fig:planning-representation}a: No-CoT answer
start, CoT immediately before \texttt{<think>} and CoT immediately after
\texttt{</think>} right before the action token. At every layer and checkpoint,
we trained out-of-sample PCA-regularized ridge probes\cite{hoerl1970ridge} to
decode planning's scaled expected-reward difference between LUM and KIP
(\emph{planning information}), subtracting a within-session circular-shift
control to remove slow temporal drift (Extended Data
Fig.~\ref{edfig:trial-alignment}a,b; Methods).

The layer-by-layer heatmap (Fig.~\ref{fig:planning-representation}b) and depth
profiles (Fig.~\ref{fig:planning-representation}c) across all 525
layer--checkpoint probes immediately refute the idea that hidden layers lack
planning signals. Reading left to right from early to deep layers, post-CoT
planning information (dark plum band in \textbf{b}; solid plum curve and shaded
gain in \textbf{c}) surged sharply in late transformer layers of Gemma4-12B
(peaking at 29.0\% target variance) and Qwen3.5-35B-A3B (18.7\%), with a modest
lift in Qwen3-14B (5.9\%) and minimal signal in GLM-4.7-Flash. Probing all four
strategies side by side before versus after CoT shows that reasoning did not
indiscriminately amplify every task variable
(Fig.~\ref{fig:planning-representation}d; Extended Data
Fig.~\ref{edfig:representation-reorganization}). Instead, CoT actively reshaped
the residual stream in parallel with its behavioural suppression of habits:
decodable reached-state history plunged from 79.3\% to 11.4\% ($-68.0$
percentage points) and action repetition dropped from 72.3\% to 32.0\% ($-40.3$
percentage points), while recent-outcome learning stayed high (39.2\% to
37.3\%) and only planning rose (9.7\% to 13.6\%).

A critical confound in linear probing is that post-reasoning activations might
merely echo raw prompt history rather than represent newly computed planning
values. Fig.~\ref{fig:planning-representation}e directly tests how much
\emph{new} planning variance CoT adds beyond pre-reasoning activations under
timing controls alone (grey bars) versus after additionally stripping out
everything predictable from a rich multi-timescale trial-history baseline (plum
bars). Under timing controls alone, CoT added 4.7\% variance on average. Once
raw trial history was controlled, the apparent gains in Qwen3-14B (0.0\%) and
GLM-4.7-Flash (0.1\%) vanished completely, illustrating how easily uncontrolled
probes can mistake history echoes for planning. Yet genuine,
history-independent planning information survived in two architectures (overall
mean 2.7\% beyond pre-reasoning activations and trial history): Gemma4-12B
gained 8.6\% and Qwen3.5-35B-A3B gained 2.0\%, whereas circular-shift negative
controls remained statistically indistinguishable from zero across every model
($-0.1\%$ to $+0.2\%$, all 95\% CIs spanning zero; Extended Data
Fig.~\ref{edfig:trial-alignment}b).

Plotting these validated internal gains (vertical axis) directly against
behavioural planning flips on conflict trials (horizontal axis) exposes the
central dissociation of our study (Fig.~\ref{fig:planning-representation}f;
identical ordering against held-out $\Delta\mathrm{CVLL}$ in Extended Data
Fig.~\ref{edfig:trial-alignment}c). Gemma4-12B sits high on the left—generating
four times more new hidden-layer planning information during CoT than
Qwen3.5-35B-A3B ($+8.6\%$ versus $+2.0\%$ variance)—yet planning flipped nearly
four times fewer of its conflict decisions (2.4\% versus 9.0\%, and $+0.06\%$
versus $+0.84\%$ overall choice-likelihood gain). Stronger internal encoding
across architectures thus did not translate into stronger behavioural control.
Fig.~\ref{fig:planning-representation}g zooms into Gemma4-12B's selected
late-layer out-of-fold probe (Layer 47 in four outer folds and Layer 48 in fold
0) to pinpoint how that decoupling works trial by trial (Methods). In the top
scatter, probe readout tracks true $\widetilde{\Delta\mathrm{MBr}}$ with
virtually identical fidelity whether Gemma4-12B is in its lowest-planning
behavioural tercile ($r=0.52$, $\Delta R^2=+0.174$ over the history baseline)
or its highest-planning tercile ($r=0.52$, $\Delta R^2=+0.162$), proving that
the hidden planning signal stays sharp even when behavioural planning weight
collapses. In the bottom scatter across conflict trials ($n=4{,}280$), where
the history baseline itself inverted negatively ($r=-0.19$ when obeying
planning and $-0.47$ when ignoring it), the late-layer probe aligned positively
when Gemma4-12B followed planning ($r=0.32$, sign accuracy 58.0\%) but
flattened to $r=0.00$ when it ignored planning (sign accuracy 38.8\%, still
$+0.468$ $\Delta R^2$ above the inverted baseline). Encoding planning
information in hidden layers and recruiting it to govern action therefore
decoupled both across architectures and within individual conflict trials.

\subsection{Joint four-track dissection of a single held-out CoT session}%
\label{sec:results-three-layer}

\begin{figure}[!t]
  \centering
  \includegraphics[width=\textwidth]{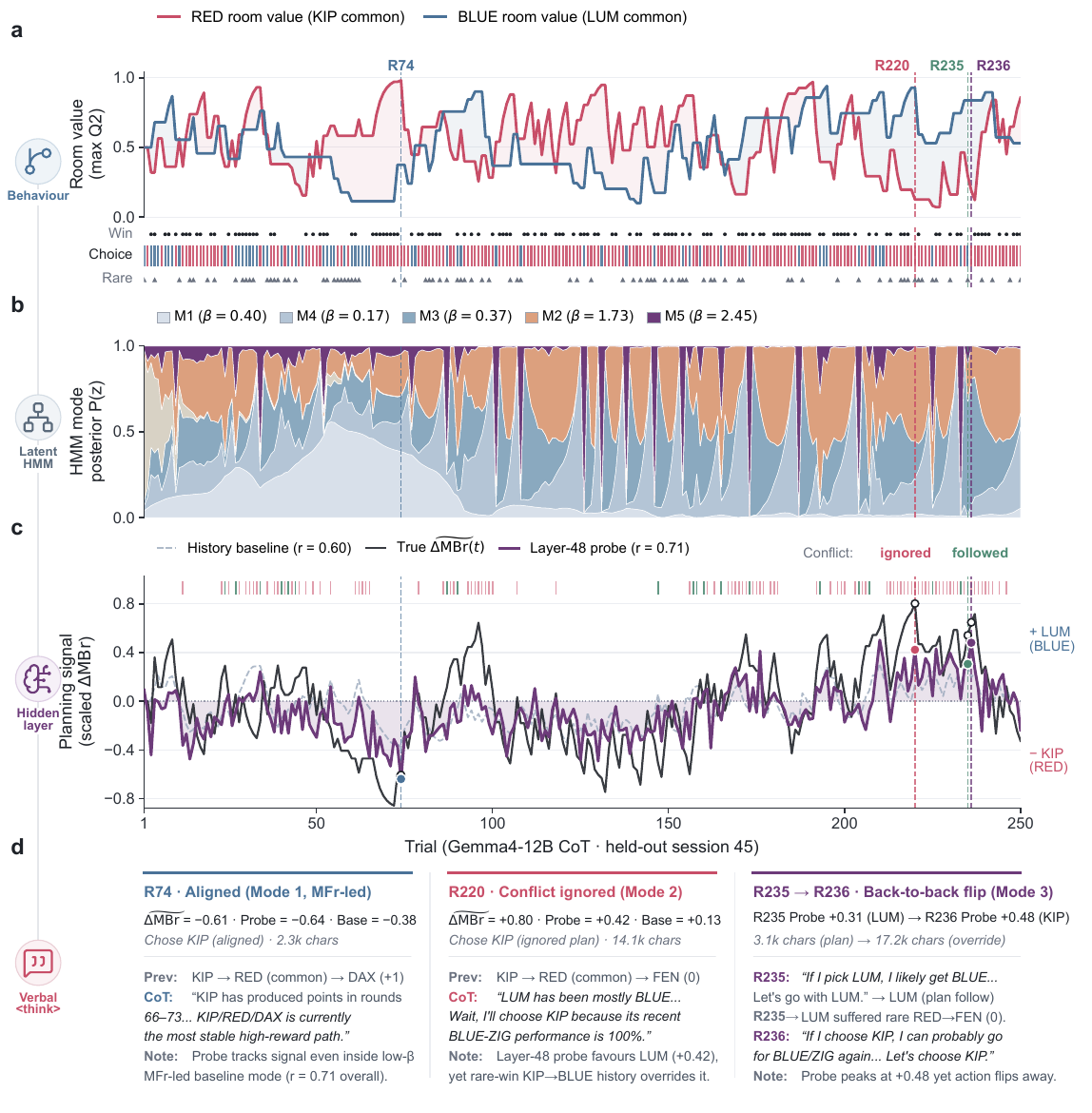}
  \caption{\textbf{Four-track panoramic recording of a single held-out CoT
  session.}
  Four synchronized measurement levels sharing the same trial 1--250 timeline
  for untouched held-out Gemma4-12B CoT session 45 (outer fold 0, $K=6$;
  vertical dashed lines align spotlight trials R74, R220, R235 and R236 across
  every track).
  \textbf{a,} Behaviour and environment: learned Stage-2 room values ($\max
  Q_2$: RED room, rose; BLUE room, steel blue) above observed trial outcomes,
  Stage-1 choices and rare transitions.
  \textbf{b,} Latent HMM dynamics: stacked out-of-fold smoothed posterior
  probabilities across active behavioural modes, showing low-planning baseline
  Mode 1 ($\beta_{\mathrm{MBr}}=0.40$), other low-planning modes (M4, 0.17; M3,
  0.37) and high-planning modes (M2, 1.73; M5, 2.45).
  \textbf{c,} Hidden-layer readout: out-of-fold Layer-48 linear-probe
  prediction (plum, $r=0.71$, $R^2=0.459$) overlaid on the true scaled planning
  signal $\widetilde{\Delta\mathrm{MBr}}(t)$ (black) and the trial-history
  baseline (dashed grey, $r=0.60$); ticks along the top mark all 111 conflict
  trials (rose, planning ignored; sage, planning followed).
  \textbf{d,} Verbal \texttt{<think>} cards: verbatim excerpts pinned to R74
  (aligned tracking), R220 (conflict ignored despite a $+0.42$ probe signal)
  and back-to-back reversal from R235 to R236 despite a $+0.48$ probe peak.}
  \label{fig:three-layer}
\end{figure}

Population summaries still leave a final question: do bright hidden-layer
planning signals, fluent map verbalization and non-planning actions occur on
separate sessions or trials, or can they coexist on the very same decision? To
answer this directly, Fig.~\ref{fig:three-layer} aligns all four measurement
levels vertically on one shared 1--250 trial axis for a single untouched
held-out Gemma4-12B CoT session (session 45, outer fold 0, where inner
cross-validation selected Layer 48 and $K=6$ fit-local modes), with vertical
dashed lines pinning four spotlight trials across every track. Reading top to
bottom, the behaviour track (Fig.~\ref{fig:three-layer}a) shows the model
tracking drifting RED- and BLUE-room reward values across all 250 trials, while
the latent-mode track directly underneath (Fig.~\ref{fig:three-layer}b) shows
the agent cycling through five active modes (20 Viterbi switches, shifting from
an MFr-led baseline mode in the first half to rapid multi-mode alternation
after trial 147). On the hidden-layer track below it
(Fig.~\ref{fig:three-layer}c), the plum Layer-48 probe hugs the black true
scaled planning signal $\widetilde{\Delta\mathrm{MBr}}(t)$ tightly across the
entire session—including low-$\beta_{\mathrm{MBr}}$ baseline stretches
($r=0.71$ versus $r=0.60$ for the dashed history baseline, $R^2=0.459$)—even as
the rose tick marks along the top reveal that most of the 111 conflict trials
were ignored.

The three verbatim \texttt{<think>} cards at the bottom
(Fig.~\ref{fig:three-layer}d) make this readout bottleneck concrete across four
spotlight trials. First, on aligned trial R74 inside low-planning Mode 1
($\beta_{\mathrm{MBr}}=0.40$), the Layer-48 probe closely matched true
$\widetilde{\Delta\mathrm{MBr}}$ ($-0.64$ versus $-0.61$; baseline $-0.38$) and
a concise 2,310-character trace chose KIP, confirming accurate tracking when
strategies agreed. Second, on late conflict trial R220 (Mode 2), BLUE-room ZIG
strongly outperformed RED-room options ($\widetilde{\Delta\mathrm{MBr}}=+0.80$
favouring LUM) and the Layer-48 probe signalled $+0.42$, more than triple the
history baseline ($+0.13$). Yet over 14,054 characters of deliberation, the
model explicitly wrote \emph{``LUM has been mostly BLUE''} before chasing two
prior rare KIP$\to$BLUE wins and staying with KIP. Most strikingly, rounds 235
and 236 captured an immediate back-to-back reversal inside habit-weighted Mode
3. On R235, a $+0.31$ probe signal paired with a brief 3,088-character trace
that applied the transition map to pick LUM (\emph{``If I pick LUM, I likely
get BLUE\ldots Let's go with LUM''}). After LUM suffered one rare transition to
an unrewarded RED room, the Layer-48 planning signal surged even higher to
$+0.48$ on R236, yet deliberation expanded 5.6-fold to 17,155 characters and
flipped away from planning back to KIP. Together with the population patterns
in Figs.~\ref{fig:average-control}--\ref{fig:planning-representation}, this
single-session recording closes the loop: fluent transition-map verbalization
and sharp hidden-layer planning readouts can coexist on the exact same trial
with non-planning action control.

\section{Discussion}\label{sec:discussion}

Together, these findings separate encoding planning information from using it
to govern action. Across four open-weights language-model families on a
drifting two-step task, CoT reasoning made planning measurable in both
behaviour and hidden-layer activations, yet failed to make planning the
strategy that determined Stage-1 actions. Rather than converting language
agents into model-based planners, CoT broke raw action repetition primarily by
amplifying recent-outcome learning. Models became far more sensitive to whether
the preceding trial paid off, even after rare transitions where planning
recommended the opposite action. When strategies collided on conflict trials,
planning nudged choice probabilities only slightly, overturned fewer than 5\%
of decisions and never led any behavioural mode, even when models generated
thousands of characters of internal deliberation per choice.

This dissociation exposes a concrete evaluation and safety blind spot for
reasoning language agents\cite{yao2023react,schick2023toolformer,
shinn2023reflexion,kambhampati2024cantplan,snell2025testtime,
guo2025deepseekr1}. Safe deployment in dynamic environments requires agents
that recompute actions from downstream consequences rather than repeating
recently rewarded commands. Recent AI-safety frameworks increasingly propose
CoT monitoring as a front-line oversight mechanism while noting its potential
fragility\cite{baker2025monitoring,korbak2025monitorability}, complementing
studies showing that verbal explanations can fail to faithfully reflect what
caused a model's output\cite{turpin2023unfaithful,lanham2023faithfulness,
lyu2023faithful,paul2024making,chen2025reasoning,arcuschin2025wild}. Our
results reveal a parallel gap for white-box representation monitoring and
linear-probe auditing\cite{zou2023representation,goldowskydill2025probes}. Even
when linear probes recover genuine, history-independent planning information
after reasoning and CoT suppresses competing habit traces inside the residual
stream, that internal signal need not govern what action the model takes.
Treating measurable planning signals in task reward, CoT text or hidden-layer
readouts as proof of decision control therefore overstates how reliably
language agents will adapt when environmental contingencies
shift\cite{suzgun2025belief}.

Why does CoT compute transition-aware representations without letting them
govern action? Two complementary mechanisms are consistent with our findings.
First, our factor decomposition in Fig.~\ref{fig:average-control}c shows that
planning and recent-outcome learning supplied virtually identical pre-action
signal strength under CoT (0.255 versus 0.255), whereas downstream choice
readout weighted recent outcomes 6.3 times more strongly. Combined with the exploratory late-trace verdict collapse in
Fig.~\ref{fig:planning-conflict}a and the persistent late-layer signal in
Fig.~\ref{fig:planning-representation}g, this pattern points to a
\emph{policy-readout bottleneck}: test-time reasoning updates world-state
representations inside late residual streams, yet final action selection
remains anchored to simpler outcome-matching heuristics.
Second, post-training for reasoning language models predominantly reinforces
final-answer accuracy across static problem distributions rather than
counterfactual adaptation under drifting transition structures. In practical
terms, auditing autonomous agents therefore requires more than inspecting
aggregate benchmarks, reading CoT logs or training linear probes; evaluators
should explicitly pair transition-reversal conflict probes with latent-policy
attribution to verify that encoded world models causally drive action when
heuristics disagree.

Detecting this gap required moving beyond aggregate accuracy and average stay
metrics. Drawing on experimental designs from cognitive and systems
neuroscience\cite{daw2005uncertainty,daw2011modelbased,dolan2013goals,
lee2014arbitration,miller2017hippocampus,mattar2018replay,
kriegeskorte2018cognitive,richards2019deep,momennejad2023rubric,
zador2023neuroai}, our framework pairs conflict-trial counterfactuals with
dynamic latent-mode modelling\cite{calhoun2019internal,ashwood2022strategies,
bolkan2022opponent,venditto2024dynamic}. Earlier behavioural evaluations of
language models relied on aggregate common-versus-rare stay
differences\cite{binz2023gpt3,codaforno2024cogbench,yax2024reasoning,
binz2025centaur}, which can appear robustly positive even while recent-outcome
learning and cost--benefit arbitration favour simpler
heuristics\cite{otto2013curse,akam2015simple,kool2016payoff,
kool2017costbenefit,feher2020humans}. In human two-step studies, continuous
cursor tracking similarly revealed intact structural knowledge in the absence
of model-based choice\cite{konovalov2020structure}. Our controlled
residual-stream probes uncover an analogous dissociation inside transformer
layers, echoing evidence that internal representations and behavioural policies
need not align one-to-one\cite{du2025object,lindsey2025biology}. This
parallel is methodological rather than biological: both brains and language
models can maintain multiple competing decision variables behind a single
discrete choice, so establishing which variable governs action requires testing
direct conflict.

Four boundaries frame these conclusions and define clear next experiments.
First, our task intentionally used abstract, non-semantic tokens (KIP, LUM,
DAX, FEN, MOP, ZIG), mirroring the abstract symbols originally used in human
two-step studies\cite{daw2011modelbased} so models could not exploit
pretraining world-knowledge shortcuts\cite{lampinen2024content}. Because
meaningful semantic cover stories can facilitate model-based inference in
humans\cite{feher2020humans}, testing whether rich domain semantics, external
symbolic verifiers\cite{kambhampati2024cantplan} or larger frontier reasoning
architectures shift the balance between recent outcomes and planning remains an
important empirical question. Second, both CoT and No-CoT received an identical
drift-awareness and exploration reminder to prevent degenerate single-arm
lock-in\cite{krishnamurthy2024explore}, without explicit instructions to
execute transition-based planning. Our results therefore characterize
\emph{spontaneous} strategy emergence under standard reward-maximization
instructions rather than maximum planning capacity under explicit algorithmic
prompting. Because autonomous deployments typically specify goals rather than
inference procedures, measuring how explicit planning prompts shift this
balance is a natural next step. Third, our hidden Markov model defines planning
from online transition-count estimates and summarizes recurring behavioural
mixtures as latent modes rather than localized circuits\cite{elhage2021circuits,
olsson2022induction,wang2023ioi}. Fourth, linear probing establishes linear
decodability rather than causal necessity or
sufficiency\cite{hewitt2019probes,elazar2021amnesic,ravichander2021probing,
geiger2021causal,belinkov2022probing,meng2022locating}. Combining
conflict-trial outcome-devaluation tests with direct causal activation
interventions (amplifying or suppressing Gemma4-12B's late-layer planning
direction\cite{li2023othellogpt,nanda2023linear,marks2024truth} while auditing
CoT reasoning dynamics) will directly test whether encoded planning signals can
be recruited to govern action. More broadly, evaluating reasoning agents
requires measuring not only what models say or encode, but which strategy wins
when competing strategies disagree.

\section{Methods}\label{sec:methods}

\phantomsection
\subsection{Language models and experimental protocol}

We evaluated four open-weights instruction-tuned language models spanning three
model lineages: Qwen3-14B\cite{yang2025qwen3},
Gemma4-12B\cite{gemmateam2026gemma4}, GLM-4.7-Flash\cite{glmteam2026glm47flash}
and Qwen3.5-35B-A3B\cite{qwenteam2026qwen35} (Supplementary
Table~\ref{stab:model-inventory}). Each model completed the two-step task under
two conditions. With CoT reasoning enabled, the model's native thinking mode
was active so it generated intermediate reasoning before outputting its final
action label. With CoT reasoning disabled (No-CoT), native thinking was turned
off and output length was restricted to a direct action label. In both
conditions, the prompt asked only for the chosen action label and did not
request an explanation. Models were served locally via vLLM using
vendor-recommended decoding settings at temperature 1.0, with nucleus sampling
$p=1.0$ for Qwen3-14B (both conditions) and Qwen3.5-35B-A3B (CoT), and $p=0.95$
for the remaining cells; exact model checkpoint identifiers and frozen
configurations accompany the public repository. Maximum generation length was
20,000 tokens for CoT and 50 tokens for No-CoT.

Every model--condition cell consisted of 50 independent sessions of 250 trials
(session indices 0--49; Supplementary Table~\ref{stab:analysis-inventory}).
The same 50 environment-seed schedules were shared across all eight cells,
creating matched clusters across models and conditions. On each trial, the
prompt displayed the identical task instructions across both CoT and No-CoT
conditions, the cumulative score and the complete trial history (all previous
Stage-1 actions, Stage-2 states, Stage-2 actions and rewards). To prevent
degenerate single-option lock-in in a non-stationary bandit
setting\cite{krishnamurthy2024explore}, the instructions explicitly noted that
option reward probabilities drift over time and advised prioritizing options
not tried for many rounds (\emph{``The reward for each choice changes over
time\ldots To maximize your long-term total score, you must actively gather
information. If an option has not been tried for many rounds, you should
prioritize exploring it to avoid missing potentially high rewards, even if this
carries short-term risk''}). Transition probabilities, which Stage-2 state was
common for each Stage-1 action and any explicit planning algorithm were not
stated. Option display order was randomized
independently at both stages on every trial. Responses were parsed as one of
the displayed action labels, allowing up to five retries on invalid format. All
400 sessions completed cleanly (100,000 Stage-1 actions and 100,000 Stage-2
actions); no session or trial was excluded.

\subsection{Two-step task and raw repetition analysis}

On each trial $t$, the model first chose a Stage-1 action $a^1_t\in\{\text{KIP},
\text{LUM}\}$. KIP transitioned to State A with probability 0.70 (common) and
to State B with probability 0.30 (rare); LUM had the opposite probabilities
(0.70 to State B, 0.30 to State A). In the task prompts, State A and State B
were presented as the RED and BLUE rooms, respectively. In the reached Stage-2
state $s^2_t$, the model chose a Stage-2 action $a^2_t$ (DAX or FEN in State A;
MOP or ZIG in State B) and received a binary reward $r_t\in\{0,1\}$.

Reward probabilities for the four Stage-2 actions began at 0.60 (DAX), 0.30
(FEN), 0.40 (MOP) and 0.70 (ZIG) and drifted independently after every trial:
\begin{equation}
 p_{j,t+1}=\mathcal{R}_{[0.25,0.75]}\!\left(p_{j,t}+\epsilon_{j,t}\right),
 \qquad \epsilon_{j,t}\sim\mathcal{N}(0,0.05^2),
\end{equation}
where $\mathcal{R}_{[0.25,0.75]}$ reflects probabilities at 0.25 and 0.75.
Rewards were Bernoulli draws from the pre-drift probability.

For the raw Stage-1 repetition analysis (Fig.~\ref{fig:average-control}a,b), we
analysed trials 2--250 and computed session-level probabilities of repeating
the previous Stage-1 action after common--reward ($P_{\mathrm{CR}}$),
rare--reward ($P_{\mathrm{RR}}$), common--no reward ($P_{\mathrm{CN}}$) and
rare--no reward ($P_{\mathrm{RN}}$) trials. The reward main effect and
reward-by-transition interaction were defined as
\begin{align}
 E_{\mathrm{reward}} &= \tfrac{1}{2}\left[(P_{\mathrm{CR}}+P_{\mathrm{RR}})
 -(P_{\mathrm{CN}}+P_{\mathrm{RN}})\right],\\
 E_{\mathrm{reward\times transition}} &= \tfrac{1}{2}
 \left[(P_{\mathrm{CR}}-P_{\mathrm{RR}})
 -(P_{\mathrm{CN}}-P_{\mathrm{RN}})\right].
\end{align}
CoT minus No-CoT contrasts were computed within matched environment seeds, with
two-sided centred matched-cluster bootstrap $P$ values Holm-adjusted across the
four previous-trial types (Benjamini--Hochberg false-discovery-rate
adjustments\cite{benjamini1995fdr} yielded identical significance decisions at
$P<0.001$).

\subsection{Hidden Markov model of Stage-1 strategies}

\phantomsection
\subsubsection{Online learning variables and four strategies}
To quantify how strongly each strategy influenced Stage-1 actions, we fitted a
two-stage mixture-of-agents hidden Markov model to the observed actions and
rewards on each trial\cite{ashwood2022strategies,venditto2024dynamic}. All
learned variables reset at session boundaries. Stage-2 action values
$Q^2_t(s^2,a^2)$ and cached Stage-1 recent-outcome values were initialized to
0.5; choice and state traces were initialized to zero. After each trial, only
the chosen Stage-2 action updated its value:
\begin{equation}
 Q^2_{t+1}(s^2_t,a^2_t)=Q^2_t(s^2_t,a^2_t)
 +\alpha_2\left[r_t-Q^2_t(s^2_t,a^2_t)\right].
\end{equation}
Transition probabilities $\widehat T_t(s\mid a^1)$ were estimated online from
counts of $(a^1,s^2)$ pairs observed before trial $t$ by scoring the two
complementary 0.70/0.30 mappings; the higher-scoring mapping defined
$\widehat T_t$, initialized at 0.50/0.50 with exact ties retaining the
preceding mapping.

In the equations below, we use compact subscripts $\mathrm{MBr}$,
$\mathrm{MFr}$, $\mathrm{MBc}$ and $\mathrm{MFc}$ to denote the four strategies
introduced in the main text: \emph{planning} ($\mathrm{MBr}$),
\emph{recent-outcome learning} ($\mathrm{MFr}$), \emph{reached-state history}
($\mathrm{MBc}$) and \emph{action repetition} ($\mathrm{MFc}$).

\emph{Planning} ($\mathrm{MBr}$) combined the estimated transition
probabilities with the maximum current Stage-2 action value in each Stage-2
state:
\begin{equation}
 Q^{1,\mathrm{MBr}}_t(a^1)=\sum_s\widehat T_t(s\mid a^1)
 \max_{a^2}Q^2_t(s,a^2).
\end{equation}
\emph{Recent-outcome learning} ($\mathrm{MFr}$) updated a cached value for the
chosen Stage-1 action via SARSA($\lambda$)\cite{sutton2018reinforcement},
evaluated with the pre-reward $Q^2_t$:
\begin{equation}
\begin{split}
 Q^{1,\mathrm{MFr}}_{t+1}(a^1_t)=Q^{1,\mathrm{MFr}}_t(a^1_t)+\alpha_1
 \bigl\{&Q^2_t(s^2_t,a^2_t)-Q^{1,\mathrm{MFr}}_t(a^1_t)\\
 &+\lambda\bigl[r_t-Q^2_t(s^2_t,a^2_t)\bigr]\bigr\}.
\end{split}
\end{equation}
\emph{Action repetition} ($\mathrm{MFc}$) maintained an exponentially decaying
trace of previous Stage-1 actions\cite{lau2005matching,miller2019habits}:
\begin{equation}
 \mathbf C^1_{t+1}=(1-\alpha_{c1})\mathbf C^1_t
 +\alpha_{c1}\mathbf e_{a^1_t}.
\end{equation}
\emph{Reached-state history} ($\mathrm{MBc}$) tracked recently visited Stage-2
states and projected that trace back through the transition estimate:
\begin{equation}
 \mathbf O_{t+1}=(1-\alpha_o)\mathbf O_t+\alpha_o\mathbf e_{s^2_t},
 \qquad
 Q^{1,\mathrm{MBc}}_t(a^1)=\sum_s\widehat T_t(s\mid a^1)O_t(s).
\end{equation}

For each strategy $c\in\{\mathrm{MBr},\mathrm{MFr},\mathrm{MBc},
\mathrm{MFc}\}$, its signed advice $\Delta c_t$ was the value of LUM minus KIP.
Because the 0.70/0.30 transition difference bounds $\Delta\mathrm{MBr}_t$ and
$\Delta\mathrm{MBc}_t$ to $[-0.4,0.4]$, we prespecified the fixed scaling
$\widetilde{\Delta\mathrm{MBr}}_t=\Delta\mathrm{MBr}_t/0.4$ and
$\widetilde{\Delta\mathrm{MBc}}_t=\Delta\mathrm{MBc}_t/0.4$, leaving
$\Delta\mathrm{MFr}_t$ and $\Delta\mathrm{MFc}_t$ on their native unit range so
all four strategy signals entered on comparable scales before fitting.

\subsubsection{Behavioural modes, Stage-2 policy and optimization}
A discrete latent variable $z_t\in\{1,\ldots,K\}$ indexed the behavioural mode
on trial $t$, governed by initial distribution $\boldsymbol\pi$ and transition
matrix $A$. Let $H_{<t}$ denote the complete trial history prior to trial $t$.
Conditional on mode $k$, the Stage-1 action log-odds were
\begin{equation}
 \operatorname{logit}P(a^1_t=\mathrm{LUM}\mid z_t=k,H_{<t})=
 b^1_k+\sum_c\beta^1_{k,c}\widetilde{\Delta c}_t+\rho_1 d^1_t,
\end{equation}
where $d^1_t\in\{-1,+1\}$ controlled for randomized display order. Only the
four strategy weights $\beta^1_{k,c}$ and Stage-1 intercept $b^1_k$ varied
across behavioural modes; learning rates, traces and $\rho_1$ were shared.

Stage-2 actions entered the joint likelihood with parameters shared across all
modes:
\begin{equation}
 \operatorname{logit}P(a^2_t=+\mid s^2_t,H_{<t})=
 b^2_{s^2_t}+\beta^2_R\Delta Q^2_t+\beta^2_C\Delta C^2_t+\rho_2 d^2_t,
\end{equation}
where positive Stage-2 actions were FEN (State A) and ZIG (State B),
$\Delta Q^2_t$ and $\Delta C^2_t$ denote the positive-minus-negative Stage-2
action value and choice-trace differences in state $s^2_t$, $d^2_t$ coded
Stage-2 display order, and the Stage-2 action trace updated only for the
visited state:
\begin{equation}
 \mathbf C^2_{t+1}(s^2_t)=(1-\alpha_{c2})\mathbf C^2_t(s^2_t)
 +\alpha_{c2}\mathbf e_{a^2_t}.
\end{equation}
Because the Stage-2 likelihood factor does not depend on $z_t$, behavioural
modes reflect Stage-1 strategy mixtures only, while Stage-2 actions jointly
constrain the shared reward learning rate $\alpha_2$.

For $K>1$, each row of $A$ was parameterized by self-transition probability
$q_k=A_{kk}\sim\operatorname{Beta}(9,3)$ and conditional switch probabilities
$\mathbf v_{k,-k}\sim\operatorname{Dirichlet}([1+2/(K-1)]\mathbf 1)$, with
$\boldsymbol\pi\sim\operatorname{Dirichlet}([1+2/K]\mathbf 1)$, maintaining
comparable persistence priors across $K$ without boundary singularities.
Learning and trace parameters were logistic transforms of $\mathcal N(0,1.5^2)$
variables; reward strategy weights ($\mathrm{MBr}$, $\mathrm{MFr}$,
$\beta^2_R$) were constrained non-negative via softplus transforms of
$\mathcal N(0,3^2)$ variables; remaining coefficients had signed
$\mathcal N(0,3^2)$ priors. Maximum-a-posteriori fits used 64-bit JAX and
L-BFGS-B with analytic gradients ($\mathrm{maxiter}=5{,}000$,
$\mathrm{ftol}=10^{-12}$, $\mathrm{gtol}=10^{-6}$, 50 line-search steps),
using 20 starts during inner selection and 50 starts for outer-training refits.

\subsection{Nested cross-validation, influence, conflict trials and mode analysis}

Each of the eight model--condition cells was fitted independently using five
fixed outer session folds (40 training, 10 test sessions per fold;
Supplementary Table~\ref{stab:analysis-settings}). Inside each
outer-training set, four inner folds evaluated $K=1,\ldots,6$ and selected the
$K$ maximizing mean held-out Stage-1 natural log-likelihood per trial (choosing
the smaller $K$ for ties within $10^{-8}$ nats per trial). Models were then
refitted on all 40 outer-training sessions and scored on the 10 untouched
outer-test sessions. A reduced model without planning fixed
$\beta^1_{k,\mathrm{MBr}}=0$ and independently repeated $K$ selection and
refitting.

The unique held-out prediction gain from adding planning was defined per trial
as
\begin{equation}
 \Delta\operatorname{CVLL}^{S1}_{\mathrm{MBr}}/\text{trial}=
 \frac{1}{N_{S1}}\sum_{i,t\in\mathrm{OOF}}
 \left[\log P_{\mathrm{full}}(a^1_{it})
 -\log P_{\mathrm{no\text{-}planning}}(a^1_{it})\right],
\end{equation}
reported in Fig.~\ref{fig:average-control}f as relative choice-likelihood gain
per trial, $(\exp(\Delta\operatorname{CVLL}^{S1}_{\mathrm{MBr}}/\text{trial})
-1)\times 100\%$, and in natural-log units of nats per 100 trials
($100\times\Delta\operatorname{CVLL}^{S1}_{\mathrm{MBr}}/\text{trial}$) in
Extended Data Fig.~\ref{edfig:trial-alignment}c and Supplementary
Table~\ref{stab:primary-estimates}.

For each strategy $c$ on held-out trial $(i,t)$, its signed trial-level push on
the Stage-1 log-odds was
\begin{equation}
 e_{c,it}=\sum_k P(z_{it}=k\mid H_{i,<t})\,\beta^1_{k,c}\widetilde{\Delta c}_{it},
\end{equation}
using pre-action predictive mode probabilities. The \emph{influence} $E_c$ was
the session mean of $|e_{c,it}|$, normalized per session to percentage share
$100\times E_c/\sum_{c'}E_{c'}$ (Fig.~\ref{fig:average-control}d,e), and
decomposed into mean signal strength $A_c=\overline{|\widetilde{\Delta c}|}$
and sensitivity per unit signal $G_c=E_c/A_c$ such that $E_c=A_c G_c$
(Fig.~\ref{fig:average-control}c and Extended Data
Fig.~\ref{edfig:k-robustness}c).

A \emph{conflict trial} (Fig.~\ref{fig:planning-conflict}c) occurred when
the sign of planning's push $e_{\mathrm{MBr},it}$ opposed the sign of the
summed push of the other three strategies
$e_{\mathrm{MFr},it}+e_{\mathrm{MBc},it}+e_{\mathrm{MFc},it}$. Predicted
probabilities from the full and no-planning models were recoded onto the
Stage-1 action recommended by planning, and binary predicted-action flips were
classified across the 0.5 boundary. Descriptive CoT reasoning-length diagnostics
(Extended Data Fig.~\ref{edfig:cot-ethogram}) and verbatim conflict excerpts
(Fig.~\ref{fig:planning-conflict}e) were extracted directly from the frozen raw
trajectories sorted by $(\text{global\_session\_index},\text{round},\text{step})$.

For the behavioural-mode analysis (Fig.~\ref{fig:planning-source},
Table~\ref{tab:host-modes}), modes remained local to their outer-training fit
without assuming shared mode identities across models or folds. Within each
training mode $k$, each strategy's mode-level influence was
\begin{equation}
 f_{k,c}=\frac{\sum_t \gamma_{t,k}\,|\beta^1_{k,c}\widetilde{\Delta c}_t|}
 {\sum_t \gamma_{t,k}},
\end{equation}
where $\gamma_{t,k}$ is the smoothed mode probability on training sessions. A
mode's leading strategy was $\arg\max_c f_{k,c}$. On held-out trials, planning
influence was distributed across modes in proportion to pre-action mode
probabilities $P(z_{it}=k\mid H_{i,<t})$ and summed by each mode's leading
strategy (Table~\ref{tab:host-modes}). At the trial level, strategies were
ranked 1st to 4th by $|e_{c,it}|$ (Fig.~\ref{fig:planning-source}e), and
trial-wise log-likelihood gains
$\log P_{\mathrm{full}}(a^1_{it})-\log P_{\mathrm{no\text{-}planning}}(a^1_{it})$
were summed within each rank and expressed as percentage shares of the total
equal-model gain (Supplementary Table~\ref{stab:primary-estimates}).

\subsubsection{Latent-regime dynamics and loss-streak stratification}
To quantify trial-by-trial policy dynamics on untouched outer-test sessions
(Fig.~\ref{fig:planning-source}a,b), we computed out-of-fold smoothed mode
posteriors $\gamma_{t,k}=P(z_t=k\mid H_{1:T})$ and Viterbi state paths. The
trial-to-trial posterior shift was defined as the total variation distance
$\frac{1}{2}\sum_{k=1}^K|\gamma_{t,k}-\gamma_{t-1,k}|\in[0,1]$, summarized
across mid-session (trials 51--125) and late-session (trials 126--250) windows,
while Viterbi dwell length measured mean consecutive run length within one
mode. For loss-streak analyses (Fig.~\ref{fig:planning-source}b), trials 5--250
were stratified by consecutive unrewarded outcomes immediately preceding trial
$t$ (0 after a win, 1, 2, 3 and 4+ consecutive losses); planning's functional
share on trial $t$ was $|e_{\mathrm{MBr},it}|/\sum_c|e_{c,it}|$, averaged first
within each session and then equally across the four models, with 95\% CIs
from 10,000 matched-cluster bootstrap resamples across the 50 seeds.

\subsubsection{Exploratory chain-of-thought transcript analyses}
All verbal \texttt{<think>} analyses (Fig.~\ref{fig:planning-conflict}a,b,d,e
and Extended Data Fig.~\ref{edfig:cot-ethogram}) are exploratory descriptive
diagnostics extracted from the frozen raw trajectories and are separated
throughout from confirmatory behavioural and probing tests. Across the 49,800
Stage-1 CoT calls on trials 2--250, rule-based pattern matching tracked
explicit statement of the full common KIP$\to$RED / LUM$\to$BLUE transition
rule, broader room-transition references, exploration-rule citations, explicit
numerical calculations, mid-thought KIP$\leftrightarrow$LUM switches and
explicit reconsideration pivots (Extended Data Fig.~\ref{edfig:cot-ethogram}b).
For thought progression on rare-transition-rewarded trials
(Fig.~\ref{fig:planning-conflict}a), traces of at least 20 characters
($n=7{,}391$ of 7,396 rare-win trials; five 3--8-character traces were excluded
from 20-bin segmentation) were divided into 20 equal character-length bins
(0--100\%). Within each bin, \emph{action lean} scored directional preference
towards the planning-recommended action ($+1$) versus the non-planning stay
action ($-1$) from local KIP/LUM mentions; the raster displays 240
stratified representative traces across models and outcomes, and the curve
band shows descriptive $\pm 1.96\times\text{s.e.m.}$ across the 200 CoT
sessions. Session-level principal component analysis
(Fig.~\ref{fig:planning-conflict}b) used six standardized descriptive features
(character length, rule citation, exploration-rule citation, numerical
calculations, mid-thought flips and plan abandonment), and
Fig.~\ref{fig:planning-conflict}d displays the five normalized rule,
calculation and reconsideration features across models. Rare-win stay rates in
Extended Data Fig.~\ref{edfig:cot-ethogram}c stratified all 7,396 rare-win
trials into within-model character-length quartiles (descriptive
$\pm 1.96\times\text{s.e.m.}$ across trials).

\subsection{Hidden-layer activation probing}

Residual-stream activations\cite{elhage2021circuits,olsson2022induction} were
extracted by teacher-forcing each prompt and recorded response through the same
model across all transformer blocks (40 layers for Qwen3-14B and
Qwen3.5-35B-A3B, 48 for Gemma4-12B, 47 for GLM-4.7-Flash; 175 layers in total)
at three Stage-1 checkpoints: No-CoT answer start, CoT before reasoning and CoT
immediately after reasoning (Fig.~\ref{fig:planning-representation}a). Layer
index was mapped to normalized depth $[0,1]$. For each outer fold, the
corresponding outer-training behavioural model generated targets for both
probe-training and outer-test sessions, preventing any data leakage from test
sessions.

The primary probe target was planning information
$\widetilde{\Delta\mathrm{MBr}}_t$ (the scaled difference in expected reward
assigned by planning to LUM versus KIP); Fig.~\ref{fig:planning-representation}d
and Extended Data Fig.~\ref{edfig:representation-reorganization} applied the
same procedure to the other three strategies. Using the same five outer session
folds, we first regressed nuisance variables from activations and targets
within training sessions, standardized features, reduced dimensionality to at
most 256 randomized principal components, and selected ridge
penalties\cite{hoerl1970ridge} ($10^{-4}$ to $10^{12}$, plus a baseline-only
null option) and layer depth by inner cross-validation. The timing/technical
baseline included intercept, Stage-1 display position,
linear/quadratic/logarithmic trial trends, checkpoint token position and prompt
length. The stricter trial-history baseline additionally included lags 1--5 and
exponentially weighted histories (half-lives 1, 2, 4, 8, 16, 32 and 64 trials)
of Stage-1 actions, Stage-2 states, Stage-2 actions, rewards, action--state
matches and their reward interactions.

Held-out decodability was measured as target variance explained beyond the
baseline,
\begin{equation}
 R^2_{\mathrm{activation}}=
 \frac{\operatorname{SSE}_{\mathrm{baseline}}-\operatorname{SSE}_{\mathrm{activation}}}
 {\sum_{t\in\mathrm{test}}(y_t-\bar y_{\mathrm{train}})^2}.
\end{equation}
To measure new planning information added specifically by CoT reasoning
(Fig.~\ref{fig:planning-representation}e), the best pre-reasoning layer and
penalty were selected first and held fixed, and a separately selected
post-reasoning layer predicted the remaining residual:
\begin{equation}
 R^2_{\mathrm{post}\mid\mathrm{pre}}=
 \frac{\operatorname{SSE}_{\mathrm{best\ pre}}
 -\operatorname{SSE}_{\mathrm{best\ pre+post}}}
 {\sum_{t\in\mathrm{test}}(y_t-\bar y_{\mathrm{train}})^2}.
\end{equation}
To control for temporal autocorrelation (using a within-session circular-shift
surrogate control alongside block-resampling principles\cite{politis1994stationary}),
every probe pipeline was repeated after circularly shifting training target
residuals within each session by a seeded offset of 25--225 trials while
leaving test targets unshifted. Figure~\ref{fig:planning-representation}
reports real minus shifted scores; both components appear separately in
Extended Data Fig.~\ref{edfig:trial-alignment}.

\subsubsection{Trial-level probe linkage and single-session dissection}
For trial-level representational linkage in Gemma4-12B
(Fig.~\ref{fig:planning-representation}g; $n=12{,}500$ held-out CoT trials),
each outer fold's out-of-fold post-reasoning ridge probe prediction was taken
from the inner-CV-selected layer (Layer 47 in outer folds 1--4 and Layer 48 in
outer fold 0, 1-indexed) and reconstructed on the scaled $\widetilde{\Delta\mathrm{MBr}}_t$
axis alongside the history-rich baseline. Trials were stratified into the
bottom and top terciles (33rd and 67th percentiles) of posterior-weighted
behavioural planning weight $\bar{\beta}_{\mathrm{MBr},t}=\sum_k\gamma_{t,k}\beta^1_{k,\mathrm{MBr}}$,
and separately into conflict trials ($n=4{,}280$) where observed Stage-1 choice
followed ($n=1{,}044$) or ignored ($n=3{,}236$) planning. Subset $\Delta R^2$
compared probe versus history-baseline squared error normalized by subset
target variance (which remains strongly positive, $+0.468$, even at $r=0.00$ on
ignored conflict trials because the history baseline negatively inverted to
$r=-0.47$); sign accuracy measured agreement in sign with
$\widetilde{\Delta\mathrm{MBr}}_t$. For the four-track single-session recording
(Fig.~\ref{fig:three-layer}), held-out Gemma4-12B CoT session 45 (outer fold 0,
Layer 48, $K=6$) was selected as an illustrative untouched test session
exhibiting frequent mode switching, high overall probe tracking ($r=0.71$) and
clear conflict trials with back-to-back reversals.

\subsection{Statistics and reproducibility}

The independent statistical unit was the matched global-session /
environment-seed cluster ($n=50$ clusters). Unless noted otherwise, all
uncertainty intervals are two-sided 95\% percentile intervals from 10,000
matched cluster-bootstrap resamples\cite{efron1993bootstrap} carrying all
models and conditions from each sampled cluster together (random seeds
20260831, 20260908, 20260907 and 20260901 for
Figs.~\ref{fig:average-control}--\ref{fig:planning-representation},
respectively). Models were not refitted inside bootstrap draws. Equal-model
summaries weight the four language models equally. All log-likelihoods use
natural logarithms.

\section*{Data availability}

All 400 matched behavioural sessions (200,000 Stage-1 and Stage-2 actions,
including all 50,000 Stage-1 chain-of-thought transcripts), environment reward
schedules, frozen hidden Markov model outputs (including fixed-$K=3$ and
fixed-$K=5$ robustness refits), derived transcript-mining and latent-mode
dynamics tables, and 175-layer out-of-fold linear-probe predictions are
publicly available on Hugging Face Datasets
(\url{https://huggingface.co/datasets/IKEJAY/cot-planning-control}, CC-BY-4.0).
Frozen Source Data tables and SHA-256 checksums underlying every figure panel
accompany the code repository. Full-precision hidden-layer activation tensors
($>150\,$GB) are not hosted owing to storage size, but can be reproduced
deterministically from the released trajectories and publicly available
open-weights checkpoints (Qwen3-14B, Gemma4-12B, GLM-4.7-Flash and
Qwen3.5-35B-A3B, all served in native \texttt{bfloat16}) using the provided
teacher-forcing extraction pipeline.

\section*{Code availability}

All experiment, serving, behavioural modelling (64-bit JAX MoA-HMM), activation
probing, transcript-mining, cluster-bootstrap and figure-generation code is
publicly available on GitHub
(\url{https://github.com/IKEJAY-code/cot-planning-control}) under an MIT
License.

\section*{Acknowledgements}

This work is in part supported by the National Natural Science Foundation of
China (62476268).

\section*{Author contributions}

Y.H. designed and conducted the behavioural experiments, computational
modelling and activation-probing analyses, and drafted the manuscript. Y.H.,
W.H., Y.L., D.L. and Z.-X.C. analysed and interpreted the results and reviewed
and revised the manuscript. D.L. and Z.-X.C. supervised the study.

\section*{Competing interests}

The authors declare no competing interests.

\bibliography{references}

@article{wei2022chain,
  author  = {Wei, Jason and Wang, Xuezhi and Schuurmans, Dale and Bosma,
             Maarten and Ichter, Brian and Xia, Fei and Chi, Ed H. and Le,
             Quoc V. and Zhou, Denny},
  title   = {Chain-of-Thought Prompting Elicits Reasoning in Large Language
             Models},
  journal = {Advances in Neural Information Processing Systems},
  volume  = {35},
  pages   = {24824--24837},
  year    = {2022},
  doi     = {10.52202/068431-1800}
}

@article{kojima2022zeroshot,
  author  = {Kojima, Takeshi and Gu, Shixiang Shane and Reid, Machel and
             Matsuo, Yutaka and Iwasawa, Yusuke},
  title   = {Large Language Models Are Zero-Shot Reasoners},
  journal = {Advances in Neural Information Processing Systems},
  volume  = {35},
  pages   = {22199--22213},
  year    = {2022},
  doi     = {10.52202/068431-1613}
}

@misc{nye2021scratchpads,
  author        = {Nye, Maxwell and Andreassen, Anders Johan and Gur-Ari, Guy
                   and Michalewski, Henryk and Austin, Jacob and Bieber, David
                   and Dohan, David and Lewkowycz, Aitor and Bosma, Maarten and
                   Luan, David and Sutton, Charles and Odena, Augustus},
  title         = {Show Your Work: Scratchpads for Intermediate Computation
                   with Language Models},
  year          = {2021},
  eprint        = {2112.00114},
  archiveprefix = {arXiv},
  primaryclass  = {cs.LG}
}

@article{wang2023selfconsistency,
  author    = {Wang, Xuezhi and Wei, Jason and Schuurmans, Dale and Le, Quoc V.
               and Chi, Ed H. and Narang, Sharan and Chowdhery, Aakanksha and
               Zhou, Denny},
  title     = {Self-Consistency Improves Chain of Thought Reasoning in Language
               Models},
  journal   = {International Conference on Learning Representations},
  year      = {2023},
  url       = {https://openreview.net/forum?id=1PL1NIMMrw}
}

@article{yao2023react,
  author  = {Yao, Shunyu and Zhao, Jeffrey and Yu, Dian and Du, Nan and
             Shafran, Izhak and Narasimhan, Karthik and Cao, Yuan},
  title   = {{ReAct}: Synergizing Reasoning and Acting in Language Models},
  journal = {International Conference on Learning Representations},
  year    = {2023},
  url     = {https://openreview.net/forum?id=WE_vluYUL-X}
}

@article{yao2023tot,
  author  = {Yao, Shunyu and Yu, Dian and Zhao, Jeffrey and Shafran, Izhak and
             Griffiths, Thomas L. and Cao, Yuan and Narasimhan, Karthik},
  title   = {Tree of Thoughts: Deliberate Problem Solving with Large Language
             Models},
  journal = {Advances in Neural Information Processing Systems},
  volume  = {36},
  pages   = {11809--11822},
  year    = {2023}
}

@article{shinn2023reflexion,
  author  = {Shinn, Noah and Cassano, Federico and Gopinath, Ashwin and
             Narasimhan, Karthik and Yao, Shunyu},
  title   = {Reflexion: Language Agents with Verbal Reinforcement Learning},
  journal = {Advances in Neural Information Processing Systems},
  volume  = {36},
  pages   = {8634--8652},
  year    = {2023}
}

@article{schick2023toolformer,
  author  = {Schick, Timo and Dwivedi-Yu, Jane and Dess{\`i}, Roberto and
             Raileanu, Roberta and Lomeli, Maria and Hambro, Eric and
             Zettlemoyer, Luke and Cancedda, Nicola and Scialom, Thomas},
  title   = {Toolformer: Language Models Can Teach Themselves to Use Tools},
  journal = {Advances in Neural Information Processing Systems},
  volume  = {36},
  pages   = {68539--68551},
  year    = {2023},
  doi     = {10.52202/075280-2997}
}

@article{guo2025deepseekr1,
  author  = {Guo, Daya and Yang, Dejian and Zhang, Haowei and Song, Junxiao and
             Wang, Peiyi and Zhu, Qihao and Xu, Runxin and Zhang, Ruoyu and
             Ma, Shirong and Bi, Xiao and others},
  title   = {{DeepSeek-R1} Incentivizes Reasoning in {LLMs} through
             Reinforcement Learning},
  journal = {Nature},
  volume  = {645},
  number  = {8081},
  pages   = {633--638},
  year    = {2025},
  doi     = {10.1038/s41586-025-09422-z}
}

@article{snell2025testtime,
  author    = {Snell, Charlie and Lee, Jaehoon and Xu, Kelvin and Kumar, Aviral},
  title     = {Scaling {LLM} Test-Time Compute Optimally Can Be More Effective
               Than Scaling Model Parameters},
  journal   = {International Conference on Learning Representations},
  year      = {2025},
  eprint    = {2408.03314},
  archiveprefix = {arXiv}
}

@article{valmeekam2023planning,
  author  = {Valmeekam, Karthik and Marquez, Matthew and Sreedharan, Sarath and
             Kambhampati, Subbarao},
  title   = {On the Planning Abilities of Large Language Models: A Critical
             Investigation},
  journal = {Advances in Neural Information Processing Systems},
  volume  = {36},
  pages   = {75993--76005},
  year    = {2023}
}

@article{kambhampati2024cantplan,
  author    = {Kambhampati, Subbarao and Valmeekam, Karthik and Guan, Lin and
               Verma, Mudit and Stechly, Kaya and Bhambri, Siddhant and
               Saldyt, Lucas and Murthy, Anil},
  title     = {{LLMs} Can't Plan, But Can Help Planning in {LLM}-Modulo
               Frameworks},
  journal   = {Proceedings of the 41st International Conference on Machine
               Learning},
  year      = {2024},
  eprint    = {2402.01817},
  archiveprefix = {arXiv}
}

@article{turpin2023unfaithful,
  author  = {Turpin, Miles and Michael, Julian and Perez, Ethan and Bowman,
             Samuel},
  title   = {Language Models Don't Always Say What They Think: Unfaithful
             Explanations in Chain-of-Thought Prompting},
  journal = {Advances in Neural Information Processing Systems},
  volume  = {36},
  pages   = {74952--74965},
  year    = {2023},
  doi     = {10.52202/075280-3275}
}

@misc{lanham2023faithfulness,
  author        = {Lanham, Tamera and Chen, Anna and Radhakrishnan, Ansh and
                   Steiner, Benoit and Denison, Carson and Hernandez, Danny and
                   Li, Dustin and Durmus, Esin and Hubinger, Evan and others},
  title         = {Measuring Faithfulness in Chain-of-Thought Reasoning},
  year          = {2023},
  eprint        = {2307.13702},
  archiveprefix = {arXiv},
  primaryclass  = {cs.AI}
}

@article{lyu2023faithful,
  author    = {Lyu, Qing and Havaldar, Shreya and Stein, Adam and Zhang, Li and
               Rao, Delip and Wong, Eric and Apidianaki, Marianna and
               Callison-Burch, Chris},
  title     = {Faithful Chain-of-Thought Reasoning},
  journal   = {Proceedings of the 13th International Joint Conference on
               Natural Language Processing and the 3rd Conference of the
               Asia-Pacific Chapter of the Association for Computational
               Linguistics},
  pages     = {305--329},
  year      = {2023}
}

@article{paul2024making,
  author    = {Paul, Debjit and West, Robert and Bosselut, Antoine and
               Faltings, Boi},
  title     = {Making Reasoning Matter: Measuring and Improving Faithfulness
               of Chain-of-Thought Reasoning},
  journal   = {Findings of the Association for Computational Linguistics:
               EMNLP 2024},
  pages     = {15012--15032},
  year      = {2024}
}

@misc{chen2025reasoning,
  author        = {Chen, Yanda and Benton, Joe and Radhakrishnan, Ansh and
                   Uesato, Jonathan and Denison, Carson and Schulman, John and
                   Somani, Arushi and Hase, Peter and Wagner, Misha and
                   Roger, Fabien and Mikulik, Vlad and Bowman, Samuel R. and
                   Leike, Jan and Kaplan, Jared and Perez, Ethan},
  title         = {Reasoning Models Don't Always Say What They Think},
  year          = {2025},
  eprint        = {2505.05410},
  archiveprefix = {arXiv},
  primaryclass  = {cs.CL}
}

@misc{arcuschin2025wild,
  author        = {Arcuschin, Iv{\'a}n and Janiak, Jacek and Krzyzanowski,
                   Robert and Rajamanoharan, Senthooran and Nanda, Neel and
                   Conmy, Arthur},
  title         = {Chain-of-Thought Reasoning in the Wild Is Not Always
                   Faithful},
  year          = {2025},
  eprint        = {2503.08679},
  archiveprefix = {arXiv},
  primaryclass  = {cs.AI}
}

@article{binz2023gpt3,
  author  = {Binz, Marcel and Schulz, Eric},
  title   = {Using Cognitive Psychology to Understand {GPT-3}},
  journal = {Proceedings of the National Academy of Sciences},
  volume  = {120},
  number  = {6},
  pages   = {e2218523120},
  year    = {2023},
  doi     = {10.1073/pnas.2218523120}
}

@article{binz2025centaur,
  author  = {Binz, Marcel and Akata, Elif and Bethge, Matthias and Br{\"a}ndle,
             Franziska and Callaway, Fred and Coda-Forno, Julian and Dayan,
             Peter and Demircan, Can and Eckstein, Maria K. and {\'E}ltet{\H{o}},
             No{\'e}mi and Griffiths, Thomas L. and Haridi, Susanne and
             Jagadish, Akshay K. and Ji-An, Li and Kipnis, Alexander and Kumar,
             Sreejan and Ludwig, Tobias and Mathony, Marvin and Mattar, Marcelo
             and Modirshanechi, Alireza and Nath, Surabhi S. and Peterson,
             Joshua C. and Rmus, Milena and Russek, Evan M. and Saanum, Tankred
             and Schubert, Johannes A. and Schulze Buschoff, Luca M. and
             Singhi, Nishad and Sui, Xin and Thalmann, Mirko and Theis, Fabian
             J. and Truong, Vuong and Udandarao, Vishaal and Voudouris,
             Konstantinos and Wilson, Robert and Witte, Kristin and Wu, Shuchen
             and Wulff, Dirk U. and Xiong, Huadong and Schulz, Eric},
  title   = {A Foundation Model to Predict and Capture Human Cognition},
  journal = {Nature},
  volume  = {644},
  number  = {8078},
  pages   = {1002--1009},
  year    = {2025},
  doi     = {10.1038/s41586-025-09215-4}
}

@article{codaforno2024cogbench,
  author  = {Coda-Forno, Julian and Binz, Marcel and Wang, Jane X. and
             Schulz, Eric},
  title   = {{CogBench}: A Large Language Model Walks into a Psychology Lab},
  journal = {Proceedings of Machine Learning Research},
  volume  = {235},
  pages   = {9076--9108},
  year    = {2024},
  url     = {https://proceedings.mlr.press/v235/coda-forno24a.html}
}

@article{du2025object,
  author  = {Du, Changde and Fu, Kaicheng and Wen, Bincheng and Sun, Yi and
             Peng, Jie and Wei, Wei and Gao, Ying and Wang, Shengpei and
             Zhang, Chuncheng and Li, Jinpeng and Qiu, Shuang and Chang, Le
             and He, Huiguang},
  title   = {Human-Like Object Concept Representations Emerge Naturally in
             Multimodal Large Language Models},
  journal = {Nature Machine Intelligence},
  volume  = {7},
  pages   = {860--875},
  year    = {2025},
  doi     = {10.1038/s42256-025-01049-z}
}

@article{suzgun2025belief,
  author  = {Suzgun, Mirac and Gur, Tayfun and Bianchi, Federico and Ho,
             Daniel E. and Icard, Thomas and Jurafsky, Dan and Zou, James},
  title   = {Language Models Cannot Reliably Distinguish Belief from Knowledge
             and Fact},
  journal = {Nature Machine Intelligence},
  volume  = {7},
  pages   = {1780--1790},
  year    = {2025},
  doi     = {10.1038/s42256-025-01113-8}
}

@article{webb2023analogical,
  author  = {Webb, Taylor and Holyoak, Keith J. and Lu, Hongjing},
  title   = {Emergent Analogical Reasoning in Large Language Models},
  journal = {Nature Human Behaviour},
  volume  = {7},
  number  = {9},
  pages   = {1526--1541},
  year    = {2023},
  doi     = {10.1038/s41562-023-01659-w}
}

@article{hagendorff2023intuitive,
  author  = {Hagendorff, Thilo and Fabi, Sarah and Kosinski, Michal},
  title   = {Human-Like Intuitive Behavior and Reasoning Biases Emerged in
             Large Language Models but Disappeared in {ChatGPT}},
  journal = {Nature Computational Science},
  volume  = {3},
  number  = {10},
  pages   = {833--838},
  year    = {2023},
  doi     = {10.1038/s43588-023-00527-x}
}

@article{lampinen2024content,
  author  = {Lampinen, Andrew K. and Dasgupta, Ishita and Chan, Stephanie C. Y.
             and Sheahan, Hannah R. and Creswell, Antonia and Kumaran, Dharshan
             and McClelland, James L. and Hill, Felix},
  title   = {Language Models, Like Humans, Show Content Effects on Reasoning
             Tasks},
  journal = {PNAS Nexus},
  volume  = {3},
  number  = {7},
  pages   = {pgae233},
  year    = {2024},
  doi     = {10.1093/pnasnexus/pgae233}
}

@article{yax2024reasoning,
  author  = {Yax, Nicolas and Anll{\'o}, Hern{\'a}n and Palminteri, Stefano},
  title   = {Studying and Improving Reasoning in Humans and Machines},
  journal = {Communications Psychology},
  volume  = {2},
  number  = {1},
  pages   = {51},
  year    = {2024},
  doi     = {10.1038/s44271-024-00091-8}
}

@article{krishnamurthy2024explore,
  author  = {Krishnamurthy, Akshay and Harris, Keegan and Foster, Dylan J. and
             Zhang, Cyril and Slivkins, Aleksandrs},
  title   = {Can Large Language Models Explore In-Context?},
  journal = {Advances in Neural Information Processing Systems},
  volume  = {37},
  year    = {2024},
  eprint  = {2403.15371},
  archiveprefix = {arXiv}
}

@misc{schubert2024asymmetric,
  author        = {Schubert, Johannes A. and Jagadish, Akshay K. and Binz,
                   Marcel and Schulz, Eric},
  title         = {In-Context Learning Agents Are Asymmetric Belief Updaters},
  year          = {2024},
  eprint        = {2402.03969},
  archiveprefix = {arXiv},
  primaryclass  = {cs.LG},
  doi           = {10.48550/arXiv.2402.03969}
}

@book{sutton2018reinforcement,
  author    = {Sutton, Richard S. and Barto, Andrew G.},
  title     = {Reinforcement Learning: An Introduction},
  edition   = {2nd},
  publisher = {MIT Press},
  address   = {Cambridge, MA},
  year      = {2018}
}

@article{dickinson1985actions,
  author  = {Dickinson, Anthony},
  title   = {Actions and Habits: The Development of Behavioural Autonomy},
  journal = {Philosophical Transactions of the Royal Society of London.
             Series B, Biological Sciences},
  volume  = {308},
  number  = {1135},
  pages   = {67--78},
  year    = {1985},
  doi     = {10.1098/rstb.1985.0010}
}

@article{daw2005uncertainty,
  author  = {Daw, Nathaniel D. and Niv, Yael and Dayan, Peter},
  title   = {Uncertainty-Based Competition Between Prefrontal and Dorsolateral
             Striatal Systems for Behavioral Control},
  journal = {Nature Neuroscience},
  volume  = {8},
  number  = {12},
  pages   = {1704--1711},
  year    = {2005},
  doi     = {10.1038/nn1560}
}

@article{balleine2010homologies,
  author  = {Balleine, Bernard W. and O'Doherty, John P.},
  title   = {Human and Rodent Homologies in Action Control: Corticostriatal
             Determinants of Goal-Directed and Habitual Action},
  journal = {Neuropsychopharmacology},
  volume  = {35},
  number  = {1},
  pages   = {48--69},
  year    = {2010},
  doi     = {10.1038/npp.2009.131}
}

@article{glascher2010states,
  author  = {Gl{\"a}scher, Jan and Daw, Nathaniel and Dayan, Peter and
             O'Doherty, John P.},
  title   = {States versus Rewards: Dissociable Neural Prediction Error
             Signals Underlying Model-Based and Model-Free Reinforcement
             Learning},
  journal = {Neuron},
  volume  = {66},
  number  = {4},
  pages   = {585--595},
  year    = {2010},
  doi     = {10.1016/j.neuron.2010.04.016}
}

@article{daw2011modelbased,
  author  = {Daw, Nathaniel D. and Gershman, Samuel J. and Seymour, Ben and
             Dayan, Peter and Dolan, Raymond J.},
  title   = {Model-Based Influences on Humans' Choices and Striatal Prediction
             Errors},
  journal = {Neuron},
  volume  = {69},
  number  = {6},
  pages   = {1204--1215},
  year    = {2011},
  doi     = {10.1016/j.neuron.2011.02.027}
}

@article{dolan2013goals,
  author  = {Dolan, Ray J. and Dayan, Peter},
  title   = {Goals and Habits in the Brain},
  journal = {Neuron},
  volume  = {80},
  number  = {2},
  pages   = {312--325},
  year    = {2013},
  doi     = {10.1016/j.neuron.2013.09.007}
}

@article{otto2013curse,
  author  = {Otto, A. Ross and Gershman, Samuel J. and Markman, Arthur B. and
             Daw, Nathaniel D.},
  title   = {The Curse of Planning: Dissecting Multiple Reinforcement-Learning
             Systems by Taxing the Central Executive},
  journal = {Psychological Science},
  volume  = {24},
  number  = {5},
  pages   = {751--761},
  year    = {2013},
  doi     = {10.1177/0956797612463080}
}

@article{lee2014arbitration,
  author  = {Lee, Sang Wan and Shimojo, Shinsuke and O'Doherty, John P.},
  title   = {Neural Computations Underlying Arbitration Between Model-Based
             and Model-Free Learning},
  journal = {Neuron},
  volume  = {81},
  number  = {3},
  pages   = {687--699},
  year    = {2014},
  doi     = {10.1016/j.neuron.2013.11.028}
}

@article{akam2015simple,
  author  = {Akam, Thomas and Costa, Rui and Dayan, Peter},
  title   = {Simple Plans or Sophisticated Habits? State, Transition and
             Learning Interactions in the Two-Step Task},
  journal = {PLOS Computational Biology},
  volume  = {11},
  number  = {12},
  pages   = {e1004648},
  year    = {2015},
  doi     = {10.1371/journal.pcbi.1004648}
}

@article{kool2016payoff,
  author  = {Kool, Wouter and Cushman, Fiery A. and Gershman, Samuel J.},
  title   = {When Does Model-Based Control Pay Off?},
  journal = {PLOS Computational Biology},
  volume  = {12},
  number  = {8},
  pages   = {e1005090},
  year    = {2016},
  doi     = {10.1371/journal.pcbi.1005090}
}

@article{kool2017costbenefit,
  author  = {Kool, Wouter and Gershman, Samuel J. and Cushman, Fiery A.},
  title   = {Cost-Benefit Arbitration Between Multiple Reinforcement-Learning
             Systems},
  journal = {Psychological Science},
  volume  = {28},
  number  = {9},
  pages   = {1321--1333},
  year    = {2017},
  doi     = {10.1177/0956797617708288}
}

@article{miller2017hippocampus,
  author  = {Miller, Kevin J. and Botvinick, Matthew M. and Brody, Carlos D.},
  title   = {Dorsal Hippocampus Contributes to Model-Based Planning},
  journal = {Nature Neuroscience},
  volume  = {20},
  number  = {9},
  pages   = {1269--1276},
  year    = {2017},
  doi     = {10.1038/nn.4613}
}

@article{momennejad2017successor,
  author  = {Momennejad, Ida and Russek, Evan M. and Cheong, Jin H. and
             Botvinick, Matthew M. and Daw, Nathaniel D. and Gershman,
             Samuel J.},
  title   = {The Successor Representation in Human Reinforcement Learning},
  journal = {Nature Human Behaviour},
  volume  = {1},
  number  = {9},
  pages   = {680--692},
  year    = {2017},
  doi     = {10.1038/s41562-017-0180-8}
}

@article{mattar2018replay,
  author  = {Mattar, Marcelo G. and Daw, Nathaniel D.},
  title   = {Prioritized Memory Access Explains Planning and Hippocampal
             Replay},
  journal = {Nature Neuroscience},
  volume  = {21},
  number  = {11},
  pages   = {1609--1617},
  year    = {2018},
  doi     = {10.1038/s41593-018-0232-z}
}

@article{miller2019habits,
  author  = {Miller, Kevin J. and Shenhav, Amitai and Ludvig, Elliot A.},
  title   = {Habits Without Values},
  journal = {Psychological Review},
  volume  = {126},
  number  = {2},
  pages   = {292--311},
  year    = {2019},
  doi     = {10.1037/rev0000120}
}

@article{feher2020humans,
  author  = {Feher da Silva, Carolina and Hare, Todd A.},
  title   = {Humans Primarily Use Model-Based Inference in the Two-Stage Task},
  journal = {Nature Human Behaviour},
  volume  = {4},
  number  = {10},
  pages   = {1053--1066},
  year    = {2020},
  doi     = {10.1038/s41562-020-0905-y}
}

@article{konovalov2020structure,
  author  = {Konovalov, Arkady and Krajbich, Ian},
  title   = {Mouse Tracking Reveals Structure Knowledge in the Absence of
             Model-Based Choice},
  journal = {Nature Communications},
  volume  = {11},
  number  = {1},
  pages   = {1893},
  year    = {2020},
  doi     = {10.1038/s41467-020-15696-w}
}

@article{lau2005matching,
  author  = {Lau, Brian and Glimcher, Paul W.},
  title   = {Dynamic Response-by-Response Models of Matching Behavior in Rhesus
             Monkeys},
  journal = {Journal of the Experimental Analysis of Behavior},
  volume  = {84},
  number  = {3},
  pages   = {555--579},
  year    = {2005},
  doi     = {10.1901/jeab.2005.110-04}
}

@article{calhoun2019internal,
  author  = {Calhoun, Adam J. and Pillow, Jonathan W. and Murthy, Mala},
  title   = {Unsupervised Identification of the Internal States That Shape
             Natural Behavior},
  journal = {Nature Neuroscience},
  volume  = {22},
  number  = {12},
  pages   = {2040--2049},
  year    = {2019},
  doi     = {10.1038/s41593-019-0533-x}
}

@article{ashwood2022strategies,
  author  = {Ashwood, Zoe C. and Roy, Nicholas A. and Stone, Iris R. and
             {International Brain Laboratory} and Urai, Anne E. and
             Churchland, Anne K. and Pouget, Alexandre and Pillow, Jonathan W.},
  title   = {Mice Alternate Between Discrete Strategies During Perceptual
             Decision-Making},
  journal = {Nature Neuroscience},
  volume  = {25},
  number  = {2},
  pages   = {201--212},
  year    = {2022},
  doi     = {10.1038/s41593-021-01007-z}
}

@article{bolkan2022opponent,
  author  = {Bolkan, Scott S. and Stone, Iris R. and Pinto, Lucas and Ashwood,
             Zoe C. and Iravedra Garcia, Jorge M. and Herman, Alison L. and
             Singh, Priyanka and Bandi, Akhil and Cox, Julia and Zimmerman,
             Christopher A. and Cho, Jounhong Ryan and Engelhard, Ben and
             Pillow, Jonathan W. and Witten, Ilana B.},
  title   = {Opponent Control of Behavior by Dorsomedial Striatal Pathways
             Depends on Task Demands and Internal State},
  journal = {Nature Neuroscience},
  volume  = {25},
  number  = {3},
  pages   = {345--357},
  year    = {2022},
  doi     = {10.1038/s41593-022-01021-9}
}

@article{venditto2024dynamic,
  author  = {Venditto, Sarah Jo C. and Miller, Kevin J. and Brody, Carlos D.
             and Daw, Nathaniel D.},
  title   = {Dynamic Reinforcement Learning Reveals Time-Dependent Shifts in
             Strategy During Reward Learning},
  journal = {eLife},
  year    = {2024},
  doi     = {10.7554/eLife.97612.2},
  note    = {Reviewed preprint, version 2}
}

@article{alain2017probes,
  author    = {Alain, Guillaume and Bengio, Yoshua},
  title     = {Understanding Intermediate Layers Using Linear Classifier
               Probes},
  journal   = {International Conference on Learning Representations (Workshop)},
  year      = {2017},
  eprint    = {1610.01644},
  archiveprefix = {arXiv}
}

@article{hewitt2019probes,
  author  = {Hewitt, John and Liang, Percy},
  title   = {Designing and Interpreting Probes with Control Tasks},
  journal = {Proceedings of the 2019 Conference on Empirical Methods in
             Natural Language Processing and the 9th International Joint
             Conference on Natural Language Processing (EMNLP-IJCNLP)},
  pages   = {2733--2743},
  year    = {2019},
  doi     = {10.18653/v1/D19-1275}
}

@article{elazar2021amnesic,
  author  = {Elazar, Yanai and Ravfogel, Shauli and Jacovi, Alon and
             Goldberg, Yoav},
  title   = {Amnesic Probing: Behavioral Explanation with Amnesic
             Counterfactuals},
  journal = {Transactions of the Association for Computational Linguistics},
  volume  = {9},
  pages   = {160--175},
  year    = {2021},
  doi     = {10.1162/tacl_a_00359}
}

@article{ravichander2021probing,
  author    = {Ravichander, Abhilasha and Belinkov, Yonatan and Hovy, Eduard},
  title     = {Probing the Probing Paradigm: Does Probing Accuracy Entail Task
               Relevance?},
  journal   = {Proceedings of the 16th Conference of the European Chapter of
               the Association for Computational Linguistics},
  pages     = {3363--3377},
  year      = {2021}
}

@article{geiger2021causal,
  author  = {Geiger, Atticus and Lu, Hanson and Icard, Thomas and Potts,
             Christopher},
  title   = {Causal Abstractions of Neural Networks},
  journal = {Advances in Neural Information Processing Systems},
  volume  = {34},
  pages   = {9574--9586},
  year    = {2021}
}

@article{belinkov2022probing,
  author  = {Belinkov, Yonatan},
  title   = {Probing Classifiers: Promises, Shortcomings, and Advances},
  journal = {Computational Linguistics},
  volume  = {48},
  number  = {1},
  pages   = {207--219},
  year    = {2022},
  doi     = {10.1162/coli_a_00422}
}

@article{elhage2021circuits,
  author  = {Elhage, Nelson and Nanda, Neel and Olsson, Catherine and Henighan,
             Tom and Joseph, Nicholas and Mann, Ben and Askell, Amanda and Bai,
             Yuntao and Chen, Anna and Conerly, Tom and DasSarma, Nova and
             Drain, Dawn and Ganguli, Deep and Hatfield-Dodds, Zac and
             Hernandez, Danny and Jones, Andy and Kernion, Jackson and Lovitt,
             Liane and Ndousse, Kamal and Amodei, Dario and Brown, Tom and
             Clark, Jack and Kaplan, Jared and McCandlish, Sam and Olah, Chris},
  title   = {A Mathematical Framework for Transformer Circuits},
  journal = {Transformer Circuits Thread},
  year    = {2021},
  url     = {https://transformer-circuits.pub/2021/framework/index.html}
}

@article{olsson2022induction,
  author  = {Olsson, Catherine and Elhage, Nelson and Nanda, Neel and Joseph,
             Nicholas and DasSarma, Nova and Henighan, Tom and Mann, Ben and
             Askell, Amanda and Bai, Yuntao and Chen, Anna and Conerly, Tom and
             Drain, Dawn and Ganguli, Deep and Hatfield-Dodds, Zac and
             Hernandez, Danny and Johnston, Scott and Jones, Andy and Kernion,
             Jackson and Lovitt, Liane and Ndousse, Kamal and Amodei, Dario and
             Brown, Tom and Clark, Jack and Kaplan, Jared and McCandlish, Sam
             and Olah, Chris},
  title   = {In-Context Learning and Induction Heads},
  journal = {Transformer Circuits Thread},
  year    = {2022},
  eprint  = {2209.11895},
  archiveprefix = {arXiv}
}

@article{meng2022locating,
  author  = {Meng, Kevin and Bau, David and Andonian, Alex and Belinkov,
             Yonatan},
  title   = {Locating and Editing Factual Associations in {GPT}},
  journal = {Advances in Neural Information Processing Systems},
  volume  = {35},
  pages   = {17359--17372},
  year    = {2022}
}

@article{li2023othellogpt,
  author    = {Li, Kenneth and Hopkins, Aspen K. and Bau, David and Vi{\'e}gas,
               Fernanda and Pfister, Hanspeter and Wattenberg, Martin},
  title     = {Emergent World Representations: Exploring a Sequence Model
               Trained on a Synthetic Task},
  journal   = {International Conference on Learning Representations},
  year      = {2023},
  eprint    = {2210.13382},
  archiveprefix = {arXiv}
}

@article{nanda2023linear,
  author    = {Nanda, Neel and Lee, Andrew and Wattenberg, Martin},
  title     = {Emergent Linear Representations in World Models of
               Self-Supervised Sequence Models},
  journal   = {Proceedings of the 6th BlackboxNLP Workshop: Analyzing and
               Interpreting Neural Networks for NLP},
  pages     = {16--30},
  year      = {2023}
}

@article{wang2023ioi,
  author    = {Wang, Kevin Ro and Variengien, Alexandre and Conmy, Arthur and
               Shlegeris, Buck and Steinhardt, Jacob},
  title     = {Interpretability in the Wild: A Circuit for Indirect Object
               Identification in {GPT-2} Small},
  journal   = {International Conference on Learning Representations},
  year      = {2023},
  eprint    = {2211.00593},
  archiveprefix = {arXiv}
}

@article{gurnee2024space,
  author    = {Gurnee, Wes and Tegmark, Max},
  title     = {Language Models Represent Space and Time},
  journal   = {International Conference on Learning Representations},
  year      = {2024},
  eprint    = {2310.02207},
  archiveprefix = {arXiv}
}

@article{marks2024truth,
  author    = {Marks, Samuel and Tegmark, Max},
  title     = {The Geometry of Truth: Emergent Linear Structure in Large
               Language Model Representations of True/False Datasets},
  journal   = {First Conference on Language Modeling (COLM)},
  year      = {2024},
  eprint    = {2310.06824},
  archiveprefix = {arXiv}
}

@article{lindsey2025biology,
  author  = {Lindsey, Jack and Gurnee, Wes and Ameisen, Emmanuel and Chen,
             Brian and Pearce, Adam and Turner, Nicholas L. and Citro, Craig
             and Abrahams, David and Carter, Shan and Hosmer, Basil and
             Marcus, Jonathan and Sklar, Michael and Templeton, Adly and
             Bricken, Trenton and McDougall, Callum and Cunningham, Hoagy and
             Henighan, Thomas and Jermyn, Adam and Jones, Andy and Persic,
             Andrew and Qi, Zhenyi and Thompson, T. Ben and Zimmerman, Sam and
             Rivoire, Kelley and Conerly, Thomas and Olah, Chris and Batson,
             Joshua},
  title   = {On the Biology of a Large Language Model},
  journal = {Transformer Circuits Thread},
  year    = {2025},
  url     = {https://transformer-circuits.pub/2025/attribution-graphs/biology.html}
}

@article{kriegeskorte2018cognitive,
  author  = {Kriegeskorte, Nikolaus and Douglas, Pamela K.},
  title   = {Cognitive Computational Neuroscience},
  journal = {Nature Neuroscience},
  volume  = {21},
  number  = {9},
  pages   = {1148--1160},
  year    = {2018},
  doi     = {10.1038/s41593-018-0210-5}
}

@article{richards2019deep,
  author  = {Richards, Blake A. and Lillicrap, Timothy P. and Beaudoin,
             Philippe and Bengio, Yoshua and Bogacz, Rafal and Christensen,
             Amelia and Clopath, Claudia and Costa, Rui Ponte and de Berker,
             Archy and Ganguli, Surya and Gillon, Colleen J. and Hafner,
             Danijar and Kepecs, Adam and Kriegeskorte, Nikolaus and Latham,
             Peter and Lindsay, Grace W. and Miller, Kenneth D. and Naud,
             Richard and Pack, Christopher C. and Poirazi, Panayiota and
             Roelfsema, Pieter and Sacramento, Jo{\~a}o and Saxe, Andrew and
             Scellier, Benjamin and Schapiro, Anna C. and Senn, Walter and
             Wayne, Greg and Yamins, Daniel and Zenke, Friedemann and
             Zylberberg, Joel and Therien, Denis and Kording, Konrad P.},
  title   = {A Deep Learning Framework for Neuroscience},
  journal = {Nature Neuroscience},
  volume  = {22},
  number  = {11},
  pages   = {1761--1770},
  year    = {2019},
  doi     = {10.1038/s41593-019-0520-2}
}

@article{momennejad2023rubric,
  author  = {Momennejad, Ida},
  title   = {A Rubric for Human-Like Agents and {NeuroAI}},
  journal = {Philosophical Transactions of the Royal Society B:
             Biological Sciences},
  volume  = {378},
  number  = {1869},
  pages   = {20210446},
  year    = {2023},
  doi     = {10.1098/rstb.2021.0446}
}

@article{zador2023neuroai,
  author  = {Zador, Anthony M. and Escola, G. Sean and Richards, Blake A. and
             others},
  title   = {Catalyzing Next-Generation Artificial Intelligence Through
             {NeuroAI}},
  journal = {Nature Communications},
  volume  = {14},
  number  = {1},
  pages   = {1597},
  year    = {2023},
  doi     = {10.1038/s41467-023-37180-x}
}

@misc{yang2025qwen3,
  author        = {Yang, An and Li, Anfeng and Yang, Baosong and Zhang,
                   Beichen and Hui, Binyuan and Zheng, Bo and others},
  title         = {{Qwen3} Technical Report},
  year          = {2025},
  eprint        = {2505.09388},
  archiveprefix = {arXiv},
  primaryclass  = {cs.CL},
  doi           = {10.48550/arXiv.2505.09388}
}

@misc{gemmateam2026gemma4,
  author        = {{Gemma Team}},
  title         = {{Gemma 4} Technical Report},
  year          = {2026},
  eprint        = {2607.02770},
  archiveprefix = {arXiv},
  primaryclass  = {cs.CL},
  doi           = {10.48550/arXiv.2607.02770}
}

@misc{glmteam2026glm47flash,
  author = {{GLM Team}},
  title  = {{GLM-4.7-Flash} Model Card},
  year   = {2026},
  url    = {https://huggingface.co/zai-org/GLM-4.7-Flash},
  note   = {Accessed 10 September 2026}
}

@misc{qwenteam2026qwen35,
  author = {{Qwen Team}},
  title  = {{Qwen3.5}: Towards Native Multimodal Agents},
  year   = {2026},
  url    = {https://qwen.ai/blog?id=qwen3.5},
  note   = {Accessed 10 September 2026}
}

@article{hoerl1970ridge,
  author  = {Hoerl, Arthur E. and Kennard, Robert W.},
  title   = {Ridge Regression: Biased Estimation for Nonorthogonal Problems},
  journal = {Technometrics},
  volume  = {12},
  number  = {1},
  pages   = {55--67},
  year    = {1970},
  doi     = {10.1080/00401706.1970.10488634}
}

@book{efron1993bootstrap,
  author    = {Efron, Bradley and Tibshirani, Robert J.},
  title     = {An Introduction to the Bootstrap},
  publisher = {Chapman \& Hall/CRC},
  address   = {Boca Raton, FL},
  year      = {1993}
}

@article{politis1994stationary,
  author  = {Politis, Dimitris N. and Romano, Joseph P.},
  title   = {The Stationary Bootstrap},
  journal = {Journal of the American Statistical Association},
  volume  = {89},
  number  = {428},
  pages   = {1303--1313},
  year    = {1994},
  doi     = {10.1080/01621459.1994.10476870}
}

@article{benjamini1995fdr,
  author  = {Benjamini, Yoav and Hochberg, Yosef},
  title   = {Controlling the False Discovery Rate: A Practical and Powerful
             Approach to Multiple Testing},
  journal = {Journal of the Royal Statistical Society: Series B
             (Methodological)},
  volume  = {57},
  number  = {1},
  pages   = {289--300},
  year    = {1995},
  doi     = {10.1111/j.2517-6161.1995.tb02031.x}
}

@misc{baker2025monitoring,
  author        = {Baker, Bowen and Huizinga, Joost and Gao, Leo and Dou, Zehao
                   and Guan, Melody Y. and Madry, Aleksander and Zaremba,
                   Wojciech and Pachocki, Jakub and Farhi, David},
  title         = {Monitoring Reasoning Models for Misbehavior and the Risks of
                   Promoting Obfuscation},
  year          = {2025},
  eprint        = {2503.11926},
  archiveprefix = {arXiv},
  primaryclass  = {cs.AI},
  doi           = {10.48550/arXiv.2503.11926}
}

@misc{korbak2025monitorability,
  author        = {Korbak, Tomek and Balesni, Mikita and Barnes, Elizabeth and
                   Bengio, Yoshua and Benton, Joe and Bloom, Joseph and Chen,
                   Mark and Cooney, Alan and Dafoe, Allan and Dragan, Anca and
                   Emmons, Scott and Evans, Owain and Farhi, David and
                   Greenblatt, Ryan and Hendrycks, Dan and Hobbhahn, Marius and
                   Hubinger, Evan and Irving, Geoffrey and Jenner, Erik and
                   Kokotajlo, Daniel and Krakovna, Victoria and Legg, Shane and
                   others},
  title         = {Chain of Thought Monitorability: A New and Fragile
                   Opportunity for {AI} Safety},
  year          = {2025},
  eprint        = {2507.11473},
  archiveprefix = {arXiv},
  primaryclass  = {cs.AI},
  doi           = {10.48550/arXiv.2507.11473}
}

@misc{zou2023representation,
  author        = {Zou, Andy and Phan, Long and Chen, Sarah and Campbell, James
                   and Guo, Phillip and Ren, Richard and Pan, Alexander and Yin,
                   Xuwang and Mazeika, Mantas and Dombrowski, Ann-Kathrin and
                   Goel, Shashwat and Li, Nathaniel and Byun, Michael J. and
                   Wang, Zifan and Mallen, Alex and Basart, Steven and Koyejo,
                   Sanmi and Song, Dawn and Fredrikson, Matt and Kolter, J. Zico
                   and Hendrycks, Dan},
  title         = {Representation Engineering: A Top-Down Approach to {AI}
                   Transparency},
  year          = {2023},
  eprint        = {2310.01405},
  archiveprefix = {arXiv},
  primaryclass  = {cs.LG},
  doi           = {10.48550/arXiv.2310.01405}
}

@article{goldowskydill2025probes,
  author        = {Goldowsky-Dill, Nicholas and Chughtai, Bilal and Heimersheim,
                   Stefan and Hobbhahn, Marius},
  title         = {Detecting Strategic Deception with Linear Probes},
  journal       = {Proceedings of Machine Learning Research},
  volume        = {267},
  pages         = {19755--19786},
  year          = {2025},
  eprint        = {2502.03407},
  archiveprefix = {arXiv},
  primaryclass  = {cs.LG}
}

\clearpage
\setcounter{figure}{0}
\renewcommand{\figurename}{Extended Data Fig.}
\renewcommand{\theHfigure}{ED\arabic{figure}}

\begin{figure}[p]
  \centering
  \includegraphics[width=\textwidth]{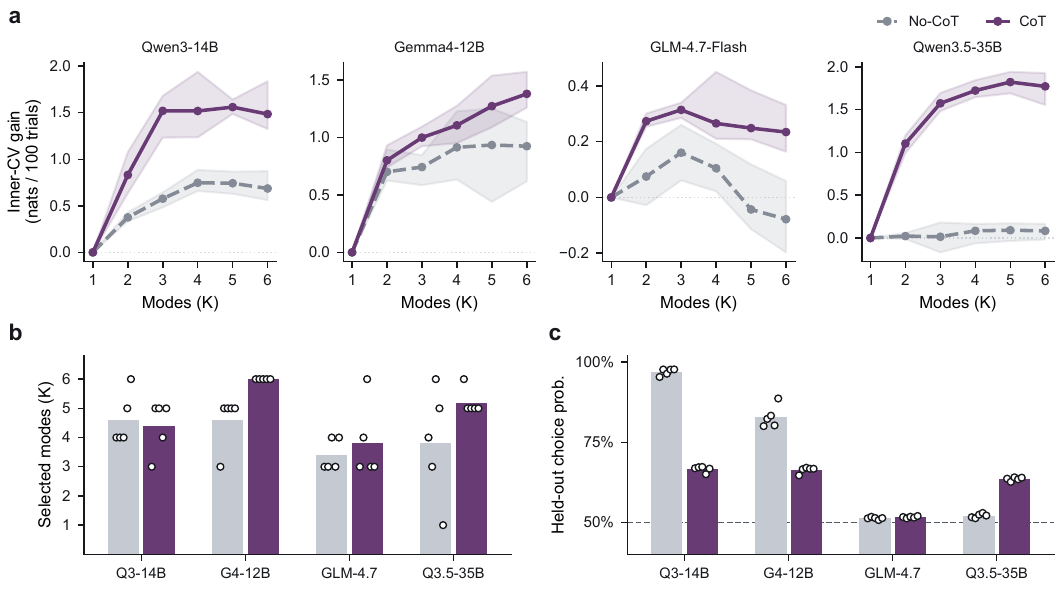}
  \caption{\textbf{Dynamic behavioural modes improve held-out Stage-1 action
  prediction.}
  \textbf{a,} Inner-cross-validation gain in Stage-1 log-likelihood (nats per
  100 trials) for hidden Markov models with $K=1,\ldots,6$ behavioural modes
  relative to $K=1$ (lines, mean across five outer-training splits; shaded
  bands, split range; grey dashed, No-CoT; plum solid, CoT).
  \textbf{b,} Number of behavioural modes ($K$) selected by inner
  cross-validation for the full four-strategy model (bars, mean across five
  outer splits; open circles, individual splits).
  \textbf{c,} Geometric mean probability assigned to observed Stage-1 actions
  in untouched outer-test sessions ($\exp\{\sum\log P(a^1)/N\}$; open circles,
  five outer folds; dashed line, 50\% chance).}
  \label{edfig:model-selection}
\end{figure}

\clearpage
\begin{figure}[p]
  \centering
  \includegraphics[width=\textwidth]{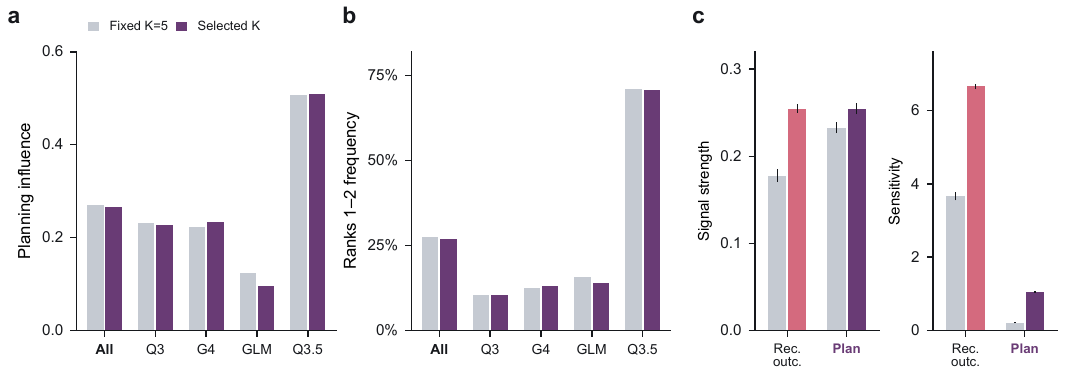}
  \caption{\textbf{Planning's subordinate role is robust to mode count and
  reflects lower decision sensitivity rather than weaker signal.}
  \textbf{a,} Mean CoT planning influence on held-out Stage-1 actions when $K$
  is fixed at $K=5$ (grey) versus selected by nested cross-validation (plum).
  \textbf{b,} Percentage of held-out CoT trials where planning ranked 1st or
  2nd in influence under fixed $K=5$ versus selected $K$. No behavioural mode
  was led by planning under either specification (0/97 selected-$K$ modes;
  0/100 fixed-$K=5$ modes).
  \textbf{c,} Factoring equal-model influence ($E=A\times G$) into pre-action
  signal strength ($A$, left) and decision sensitivity ($G$, right) for
  recent-outcome learning (rose, CoT) versus planning (plum, CoT) and No-CoT
  baselines (grey). Under CoT, signal strength is virtually identical (0.255
  versus 0.255), whereas sensitivity is 6.3 times higher for recent-outcome
  learning (6.65 versus 1.05). Error bars in \textbf{c} show 95\%
  matched-cluster bootstrap intervals.}
  \label{edfig:k-robustness}
\end{figure}

\clearpage
\begin{figure}[p]
  \centering
  \includegraphics[width=\textwidth]{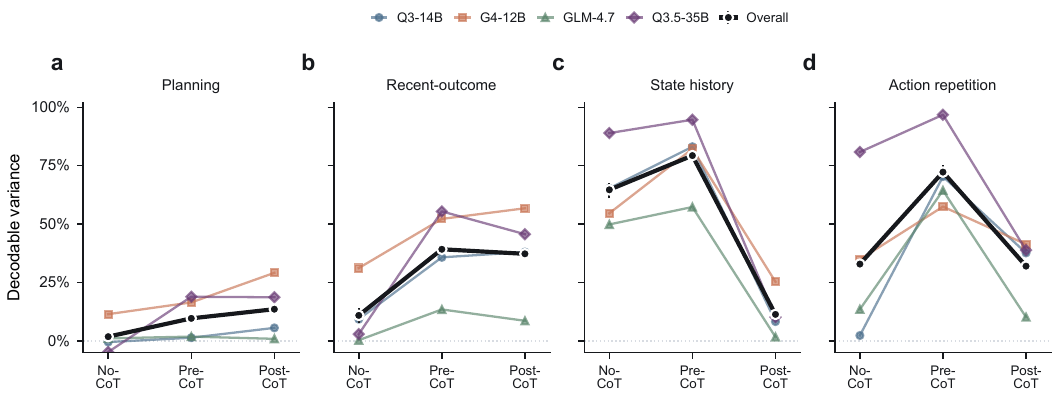}
  \caption{\textbf{CoT reasoning reorganizes rather than globally amplifies
  strategy representations across all four architectures.}
  \textbf{a--d,} Held-out linear decodability of planning (\textbf{a}),
  recent-outcome learning (\textbf{b}), reached-state history (\textbf{c}) and
  action repetition (\textbf{d}) at No-CoT answer start, before CoT reasoning
  and after CoT reasoning. Scores give control-adjusted target variance beyond
  timing controls minus the within-session circular-shift control. Coloured
  lines show individual model families; black lines show equal-model means with
  95\% matched-cluster bootstrap intervals.}
  \label{edfig:representation-reorganization}
\end{figure}

\clearpage
\begin{figure}[p]
  \centering
  \includegraphics[width=\textwidth]{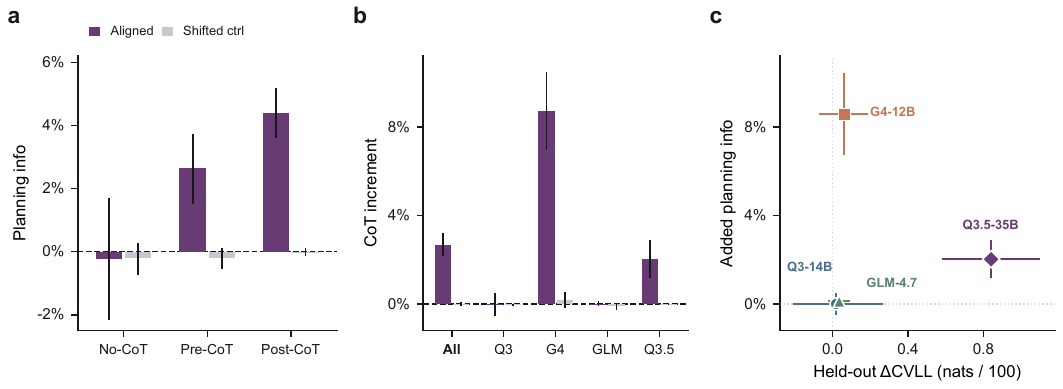}
  \caption{\textbf{Decoded planning information depends on correct trial
  alignment and decouples from held-out behavioural log-likelihood gain.}
  \textbf{a,} Equal-model held-out planning information decoded beyond the full
  trial-history baseline at each checkpoint for correctly aligned activations
  (plum) versus circularly shifted within-session controls (grey).
  \textbf{b,} Additional planning information added by CoT reasoning beyond
  pre-reasoning activations and trial history under correct (plum) versus
  circularly shifted (grey) alignment across all four families.
  \textbf{c,} Continuity check comparing history-controlled CoT planning
  information gain (vertical axis) against unique held-out Stage-1 predictive
  gain in natural-log units ($\Delta\mathrm{CVLL}$, nats per 100 trials),
  confirming the same cross-architecture dissociation between Gemma4-12B and
  Qwen3.5-35B-A3B. Error bars show 95\% matched-cluster bootstrap intervals.}
  \label{edfig:trial-alignment}
\end{figure}

\clearpage
\begin{figure}[p]
  \centering
  \includegraphics[width=\textwidth]{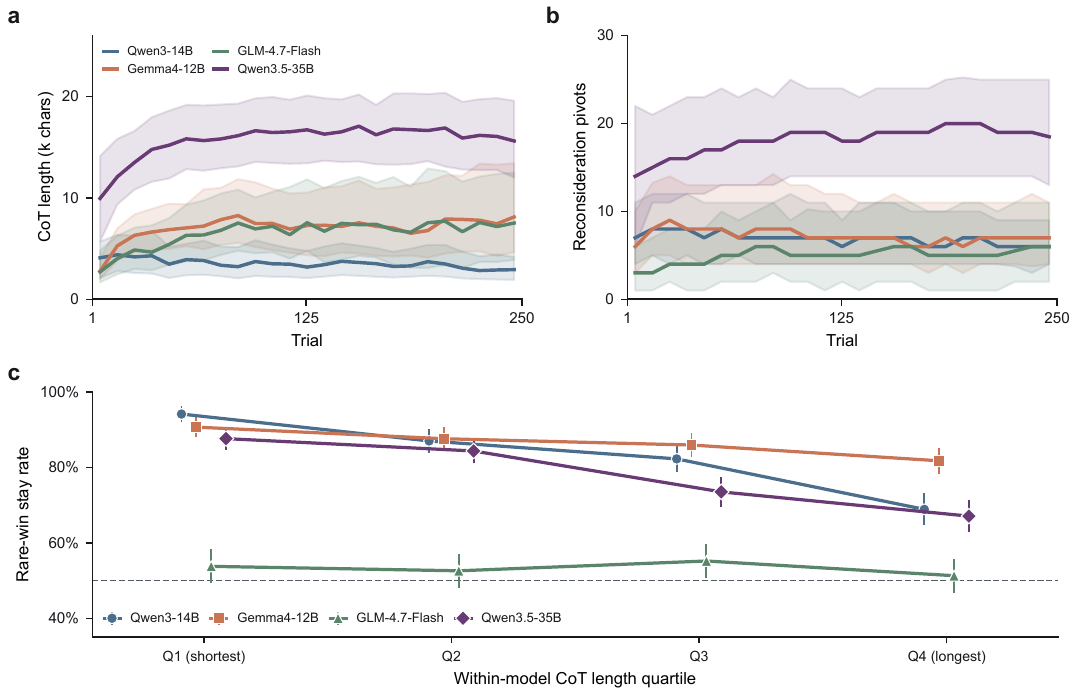}
  \caption{\textbf{Descriptive CoT deliberation trajectories, verbal
  reconsideration pivots and length-stratified rare-win stay rates across
  50,000 Stage-1 calls.}
  \textbf{a,} Stage-1 CoT reasoning length across trials 1--250 for all four
  model families (10-trial binned medians and interquartile ranges across 50
  sessions per family; $n=50{,}000$ CoT Stage-1 calls).
  \textbf{b,} Frequency of explicit verbal reconsideration pivots
  (\emph{wait}, \emph{actually}, \emph{however}, \emph{reconsider},
  \emph{instead}, \emph{on the other hand} or \emph{self-correction}) per
  Stage-1 reasoning trace across trials 1--250 (10-trial binned medians and
  interquartile ranges).
  \textbf{c,} Observed rare-transition-rewarded Stage-1 stay probability
  ($n=7{,}396$ trials) stratified by within-model CoT length quartile
  (Q1, shortest 25\%, to Q4, longest 25\%; error bars, $\pm 1.96\times\text{s.e.m.}$;
  dashed line, 50\%). Even within the longest reasoning quartile, all four
  families remain dominated by non-planning stay behaviour.}
  \label{edfig:cot-ethogram}
\end{figure}

\clearpage
\setcounter{table}{0}
\renewcommand{\tablename}{Supplementary Table}
\renewcommand{\theHtable}{S\arabic{table}}

\section*{Supplementary Information}

This Supplementary Information provides the experimental, statistical and
computational inventories supporting the Article. All primary findings and
model equations appear in the main text and Methods, and Extended Data
Figs.~1--5 appear above. Frozen Source Data tables and SHA-256 checksums
underlying every figure panel accompany the public repository.

\begin{table}[!htbp]
\centering
\caption{\textbf{Language-model, task and activation inventory.} Every
model--condition cell comprised 50 matched environment sessions of 250
complete two-step trials. ``Answer start'' denotes the start of assistant
generation in No-CoT; ``after reasoning'' denotes the end of CoT reasoning
immediately before the final Stage-1 action.}
\label{stab:model-inventory}
\footnotesize
\begin{tabularx}{\textwidth}{l c c c Y}
\toprule
Model family & Transformer blocks & Conditions & Trials per condition & Activation checkpoints \\
\midrule
Qwen3-14B & 40 & No-CoT, CoT & 12,500 & No-CoT answer start; CoT before and after reasoning \\
Gemma4-12B & 48 & No-CoT, CoT & 12,500 & No-CoT answer start; CoT before and after reasoning \\
GLM-4.7-Flash & 47 & No-CoT, CoT & 12,500 & No-CoT answer start; CoT before and after reasoning \\
Qwen3.5-35B-A3B & 40 & No-CoT, CoT & 12,500 & No-CoT answer start; CoT before and after reasoning \\
\bottomrule
\end{tabularx}
\end{table}

\begin{table}[!htbp]
\centering
\caption{\textbf{Analysis inventory and statistical units.} Trial counts list
the observations entering each analysis; all confidence intervals and tests
resampled the 50 matched global-session / environment-seed clusters. Individual
trials, folds, layers and optimizer restarts were never treated as independent
replicates.}
\label{stab:analysis-inventory}
\footnotesize
\renewcommand{\arraystretch}{1.12}
\begin{tabularx}{\textwidth}{L{0.25\textwidth} Y}
\toprule
Analysis & Quantity, observations and statistical unit \\
\midrule
Stage-1 repetition analysis & Probability of repeating the previous Stage-1 action across 99,600 consecutive-trial pairs in eight cells. CoT minus No-CoT contrasts resampled the 50 matched session clusters within each model family. \\
Strategy influence & Mean absolute push of each of the four strategies (planning, recent-outcome learning, reached-state history, action repetition) on held-out Stage-1 log-odds across 100,000 out-of-fold actions. Intervals used 10,000 resamples of the 50 matched clusters. \\
Unique prediction gain from planning & Held-out Stage-1 log-likelihood gain (nats per 100 trials) of the full hidden Markov model over an independently selected and refitted model without planning across 100,000 out-of-fold actions. \\
Conflict trials & Predicted probability and observed Stage-1 action following planning on held-out CoT trials where planning disagreed with the summed influence of the other three strategies. Intervals resampled the 50 matched clusters. \\
Behavioural-mode and rank analysis & Mode-level strategy leadership across 97 fit-local CoT behavioural modes and trial-level influence rank across 50,000 held-out CoT Stage-1 actions. The 50 matched clusters defined uncertainty. \\
Hidden-layer linear probing & Held-out planning information (\% target variance decoded beyond timing controls and full trial history) across 12,500 Stage-1 trials per model, checkpoint and target, corrected by within-session circular shift. \\
\bottomrule
\end{tabularx}
\end{table}

\clearpage
\begin{table}[!htbp]
\centering
\caption{\textbf{Cross-validation, fitting and statistical settings.} The
matched global-session / environment-seed cluster ($n=50$) served as the
independent resampling unit throughout.}
\label{stab:analysis-settings}
\footnotesize
\begin{tabularx}{\textwidth}{l Y}
\toprule
Component & Prespecified setting \\
\midrule
Behavioural outer evaluation & Five session-held-out folds; 40 training and 10 test sessions per fold and model--condition cell. \\
Behavioural inner selection & Four session folds inside each outer-training set; number of behavioural modes $K\in\{1,\ldots,6\}$ selected separately for the full and no-planning models. \\
Optimization & 20 restarts for inner selection and 50 restarts for selected outer-training refits; 64-bit JAX L-BFGS-B optimization with analytic gradients. \\
Primary behavioural prediction metric & Held-out Stage-1 natural log-likelihood gain (reported in nats per 100 trials) of the full model over the independently selected and refitted model without planning. \\
Hidden-layer probing & Same five outer session folds; nuisance regression, standardization, PCA ($\le 256$ components), layer choice and ridge penalty selected strictly inside training folds. \\
Trial-alignment negative control & Seeded non-zero circular shifts (25--225 trials) of training target residuals within each session, preserving temporal structure while breaking current-trial alignment. \\
Uncertainty & 10,000 matched cluster-bootstrap resamples with equal weighting across the four model families; fold variation was diagnostic only. \\
\bottomrule
\end{tabularx}
\end{table}

\clearpage
\begin{table}[!htbp]
\centering
\caption{\textbf{Summary of primary quantitative estimates and 95\% confidence
intervals.} Equal-model means weight the four language-model families equally;
all intervals are two-sided 95\% percentile intervals from 10,000 resamples of
the 50 matched global-session / environment-seed clusters.}
\label{stab:primary-estimates}
\scriptsize
\setlength{\tabcolsep}{3.5pt}
\renewcommand{\arraystretch}{1.06}
\begin{tabularx}{\textwidth}{>{\raggedright\arraybackslash}X r c l}
\toprule
Quantity & Estimate & 95\% CI & Unit \\
\midrule
\multicolumn{4}{l}{\textbf{Fig.~2a,b: Raw Stage-1 repetition (CoT $-$ No-CoT)}} \\
Reward main effect & $+20.7$ & $[19.5,\; 22.0]$ & pp \\
Reward $\times$ transition interaction & $+5.1$ & $[4.0,\; 6.3]$ & pp \\
Common + no reward stay & $-22.4$ & $[-23.6,\; -21.3]$ & pp \\
Rare + no reward stay & $-14.6$ & $[-16.2,\; -13.1]$ & pp \\
\addlinespace[2pt]
\multicolumn{4}{l}{\textbf{Fig.~2c--e: Strategy influence (No-CoT $\rightarrow$ CoT)}} \\
Planning & $0.054 \rightarrow 0.267$ & $\Delta +0.213\;[0.205,\; 0.221]$ & logit \\
Recent-outcome learning & $0.785 \rightarrow 1.747$ & $\Delta +0.962\;[0.896,\; 1.030]$ & logit \\
Action repetition & $2.493 \rightarrow 0.763$ & $\Delta -1.730\;[-1.821,\; -1.641]$ & logit \\
Reached-state history & $0.560 \rightarrow 0.194$ & $\Delta -0.366\;[-0.431,\; -0.294]$ & logit \\
CoT planning $-$ recent-outcome & $-1.480$ & $[-1.527,\; -1.437]$ & logit \\
\addlinespace[2pt]
\multicolumn{4}{l}{\textbf{Fig.~2f: Unique prediction gain from adding planning}} \\
CoT $-$ No-CoT (mean) & $+0.31$ & $[0.20,\; 0.42]$ & nats / 100 \\
CoT equal-model mean & $0.24$ & $[0.14,\; 0.34]$ & nats / 100 \\
CoT Qwen3.5-35B-A3B & $0.84$ & $[0.58,\; 1.10]$ & nats / 100 \\
CoT Gemma4-12B & $0.06$ & $[-0.07,\; 0.19]$ & nats / 100 \\
CoT GLM-4.7-Flash & $0.04$ & $[-0.02,\; 0.09]$ & nats / 100 \\
CoT Qwen3-14B & $0.02$ & $[-0.21,\; 0.27]$ & nats / 100 \\
\addlinespace[2pt]
\multicolumn{4}{l}{\textbf{Fig.~3c: Conflict trials under CoT}} \\
Prevalence & $37.3$ & $[36.3,\; 38.2]$ & \% trials \\
Prob.\ shift (full $-$ no-plan) & $+2.52$ & $[2.40,\; 2.63]$ & pp \\
Observed follow planning & $30.9$ & $[30.0,\; 31.9]$ & \% conflict \\
Predicted flipped to plan & $4.4$ & $[4.1,\; 4.8]$ & \% conflict \\
\addlinespace[2pt]
\multicolumn{4}{l}{\textbf{Fig.~4c--e \& Table 1: Mode leaders and trial-level planning rank under CoT}} \\
Recent-outcome-led modes & $64.9$ & $[61.7,\; 68.3]$ & \% infl. \\
Action-repetition-led modes & $33.6$ & $[30.9,\; 36.2]$ & \% infl. \\
Reached-state-led modes & $1.5$ & $[0.8,\; 2.2]$ & \% infl. \\
Rank 1 trials / $\Delta\mathrm{CVLL}$ contrib. & $3.5\%$ / $+0.075$ & $[3.3,\; 3.7]\%$ / $[0.033,\; 0.115]$ & \% / nats/100 \\
Rank 2 trials / $\Delta\mathrm{CVLL}$ contrib. & $23.5\%$ / $+0.121$ & $[22.8,\; 24.2]\%$ / $[0.066,\; 0.176]$ & \% / nats/100 \\
Ranks 1--2 combined (27.0\% trials) & $81.9$ & $31.4\%$ (1st) + $50.5\%$ (2nd) & \% of gain \\
\addlinespace[2pt]
\multicolumn{4}{l}{\textbf{Fig.~5e: Hidden-layer planning information added by CoT}} \\
Beyond timing (mean) & $4.73$ & $[4.05,\; 5.38]$ & \% var. \\
Beyond trial history (mean) & $2.68$ & $[2.14,\; 3.23]$ & \% var. \\
Beyond history, Gemma4-12B & $8.57$ & $[6.75,\; 10.43]$ & \% var. \\
Beyond history, Qwen3.5-35B-A3B & $2.02$ & $[1.16,\; 2.90]$ & \% var. \\
Beyond history, GLM-4.7-Flash & $0.12$ & $[-0.07,\; 0.30]$ & \% var. \\
Beyond history, Qwen3-14B & $0.00$ & $[-0.52,\; 0.52]$ & \% var. \\
\bottomrule
\end{tabularx}
\vspace{3pt}
\raggedright\scriptsize
Note: pp, percentage points; logit, common Stage-1 action-preference logit scale; nats / 100, nats per 100 held-out trials; \% conflict, \% of CoT conflict trials; \% infl., \% of total held-out CoT planning influence; \% var., \% of target variance decoded (real minus circular-shift control).
\end{table}

\end{document}